\documentclass[10pt]{article}
\usepackage[preprint]{preprint}
\usepackage{hyperref}
\hypersetup{hidelinks}
\usepackage{url}
\usepackage{booktabs}
\usepackage{array}
\usepackage{multirow}
\usepackage{placeins}

\usepackage{amsmath,amssymb,amsthm}
\usepackage{dsfont}  %
\usepackage{graphicx}
\usepackage{xcolor}
\usepackage{tikz}
\newif\ifshortbody\shortbodyfalse
\newcommand{\sectionref}[1]{Section~\ref{#1}}
\newcommand{\appendixref}[1]{Appendix~\ref{#1}}
\newcommand{\tableref}[1]{Table~\ref{#1}}
\newcommand{\figureref}[1]{Figure~\ref{#1}}
\makeatletter
\newcommand{\floatconts}[3]{%
  \def\fc@tbl{table}%
  \ifx\@captype\fc@tbl
    \centering #2\label{#1}\par\vspace{3pt}#3%
  \else
    \centering #3\par #2\label{#1}%
  \fi}
\makeatother

\usetikzlibrary{positioning,arrows.meta,calc}
\definecolor{circ}{RGB}{176,32,40}    %
\definecolor{disj}{RGB}{0,105,110}    %
\definecolor{boxfill}{RGB}{246,246,246}
\definecolor{boxline}{RGB}{85,85,85}
\definecolor{deadline}{RGB}{85,85,85}

\tikzset{
  box/.style={draw=boxline, fill=boxfill, rounded corners=2pt, align=center,
              font=\footnotesize, inner sep=4pt, minimum height=8mm},
  srcbox/.style={box, fill=white, thick},
  dbox/.style={box, draw=disj, fill=white},
  wbbox/.style={box, draw=circ, fill=white, thick},
  dead/.style={-{Stealth[length=2.6mm]}, semithick, draw=deadline, loosely dashed},
  flow/.style={-{Stealth[length=2.6mm]}, semithick, draw=boxline},
  cflow/.style={-{Stealth[length=2.6mm]}, semithick, draw=circ},
  dflow/.style={-{Stealth[length=2.6mm]}, semithick, draw=disj},
  ident/.style={draw=circ, double, double distance=1.2pt, semithick},
  cnote/.style={font=\footnotesize\itshape, text=circ, align=center,
                fill=white, inner sep=1.5pt},
  dnote/.style={font=\footnotesize\itshape, text=disj, align=center,
                fill=white, inner sep=1.5pt},
  gnote/.style={font=\footnotesize\itshape, text=black!75, align=center,
                fill=white, inner sep=1.5pt},
  cnotes/.style={font=\footnotesize\itshape, text=circ, align=center,
                fill=white, inner sep=1.5pt},
}

\title{Diagnosing Target Recovery in\\ Rule-Defined Clinical Benchmarks}

\author{\name Lili Wang$^{1}$, Jing Li$^{2}$, Xiaowen Sun$^{1}$, Xiangyu Hu$^{1}$, Zhuangzhuang Gu$^{1}$, Jian Liu$^{1}$, Srihari Nelakuditi$^{1}$, Yan Tong$^{1}$ \\
 \addr $^{1}$University of South Carolina \quad $^{2}$University of Michigan \\
 \addr \texttt{liliw@email.sc.edu}, \texttt{jingla@med.umich.edu}, \texttt{xiaowen@email.sc.edu}, \texttt{xiangyu@email.sc.edu}, \texttt{zg5@email.sc.edu}, \texttt{jianl@email.sc.edu}, \texttt{srihari@sc.edu}, \texttt{tongy@cse.sc.edu}}

\begin{document}

\maketitle

\begin{abstract}
Rule-defined proxy labels make clinical benchmarks tractable, but when the supplied features retain the information the rule reads, high predictive performance may reflect recovery of the labeling rule rather than clinical validity. We audit our own benchmark linking MIMIC-CXR and MIMIC-IV, which achieved a cross-validated, rule-defined unsafe-detection \mbox{AUROC} of $1.00$. The audit identifies three mechanisms: direct target recovery from supplied features, an image-processing route selected by label-linked availability, and case-level category assignments written back as measurements. Twelve development checks, including label permutation and feature ablation, failed to expose these mechanisms. We evaluate target reconstruction, uniform-route rescoring, and distinct-value analysis, with exact cross-validation seed invariance as a warning sign. Across four public datasets, the diagnostics identify deterministic recovery where features retain the labeling rule's inputs and raise no alarm in the early-prediction settings examined. An audit of a published emergency-department benchmark identifies none of the targeted constructions. In controlled leak-injection experiments, the alarms detect the tested exact constructions but miss partial label copies and a temporal leak that raises AUROC from $0.810$ to $0.851$. In a separate cohort of $935$ studies, report-derived edema categories predict the binary rule-based acceptance decision with mean AUROC $0.573$ across seven open-weight model annotators. This descriptive analysis provides no clinical gold standard, but distinguishes rule recovery from association with report-based evidence. The findings motivate provenance-aware audits and validation against evidence not used to construct the labels.
\end{abstract}


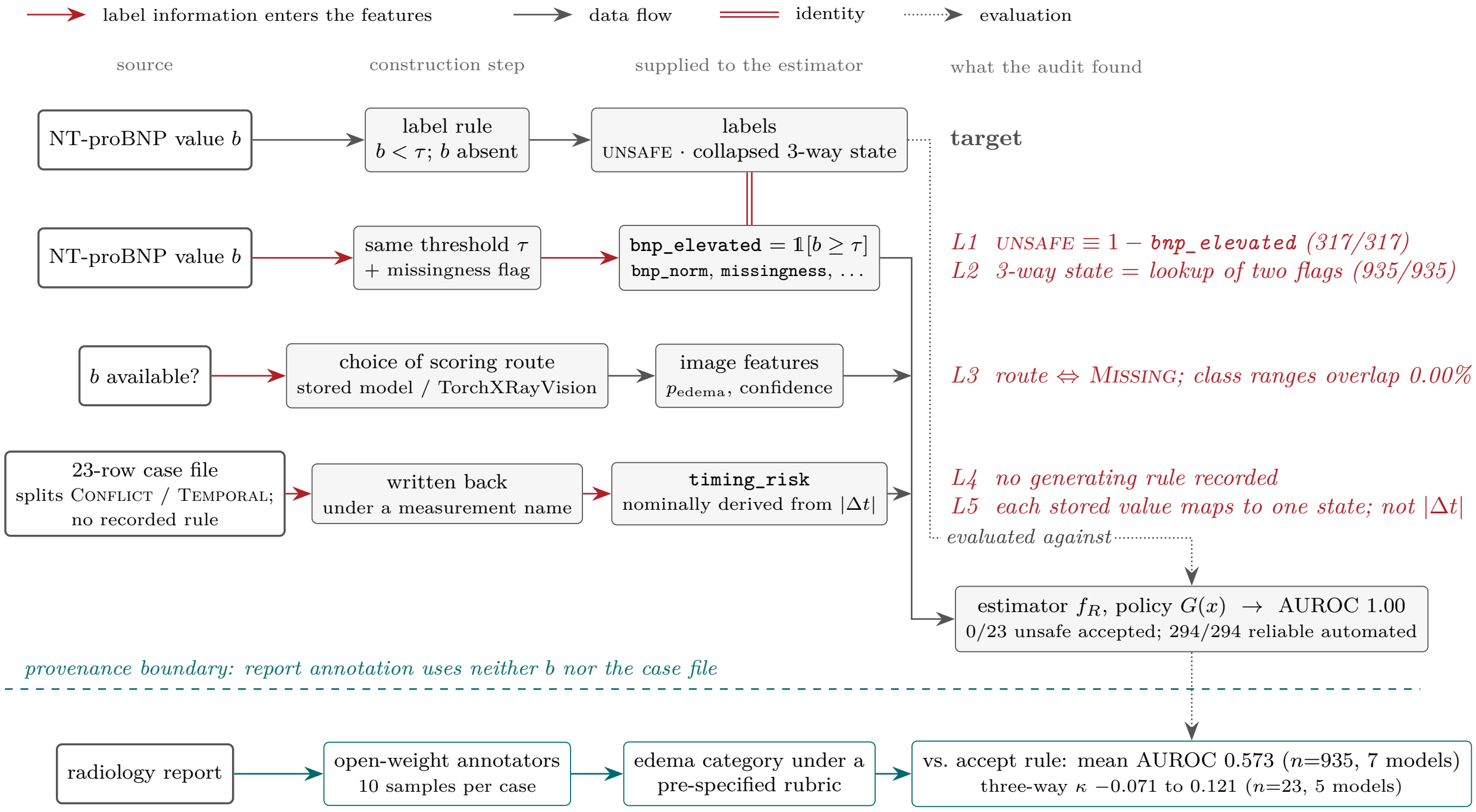
\begin{figure}[!t]
\floatconts
  {fig:provenance}%
  {\caption{Provenance of the headline results and of the report-grounded
   endpoint, read row by row. Each of the three feature rows above the
   dashed line shows a path by which label information reached the
   feature matrix: the source,
   the construction step, what the estimator received, and what the
   audit found (L1--L5). The three rows are audits of one benchmark pipeline but not of one
   evaluation cohort: the headline estimator is fitted and scored on the
   $317$ matched studies, where the route of L3 does not vary; the route
   comparison of L3 is made on all $935$. The report annotation,
   below the line, uses neither NT-proBNP nor the case file. Red arrows mark the
   steps at which label information enters the features.}}%
  {\resizebox{\textwidth}{!}{%
\begin{tikzpicture}[
  lane/.style={font=\small\bfseries, text=black!70, anchor=west},
  find/.style={font=\small\itshape, text=circ, align=left, anchor=west},
  eval/.style={flow, densely dotted},
]
\begin{scope}[font=\scriptsize, text=black!60]
\node at (0,8.3)    {source};
\node at (4.1,8.3)  {construction step};
\node at (8.2,8.3)  {supplied to the estimator};
\node[anchor=west] at (10.8,8.3) {what the audit found};
\end{scope}

\node[srcbox] (b0)   at (0,7.3)   {NT-proBNP value $b$};
\node[box]    (rule) at (4.1,7.3) {label rule\\ $b<\tau$;\ $b$ absent};
\node[box]    (lab)  at (8.2,7.3) {labels\\ \textsc{unsafe} $\cdot$ collapsed 3-way state};
\draw[flow] (b0.east) -- (rule.west);
\draw[flow] (rule.east) -- (lab.west);
\node[lane] at (10.8,7.3) {target};

\node[srcbox] (b1)   at (0,5.7)   {NT-proBNP value $b$};
\node[box]    (thr)  at (4.1,5.7) {same threshold $\tau$\\ {\scriptsize + missingness flag}};
\node[box]    (f1)   at (8.2,5.7) {\texttt{bnp\_elevated} $=\mathds{1}[b\ge\tau]$\\ {\scriptsize \texttt{bnp\_norm}, \texttt{missingness}, \ldots}};
\draw[cflow] (b1.east) -- (thr.west);
\draw[cflow] (thr.east) -- (f1.west);
\draw[ident] (f1.north) -- (lab.south);
\node[find] at (10.8,5.7) {L1\ \ \textsc{unsafe} $\equiv 1-\texttt{bnp\_elevated}$ (317/317)\\
                           L2\ \ 3-way state $=$ lookup of two flags (935/935)};

\node[srcbox] (b2)   at (0,4.1)   {$b$ available?};
\node[box]    (rt)   at (4.1,4.1) {choice of scoring route\\ {\scriptsize stored model / TorchXRayVision}};
\node[box]    (f2)   at (8.2,4.1) {image features\\ {\scriptsize $p_{\mathrm{edema}}$, confidence}};
\draw[cflow] (b2.east) -- (rt.west);
\draw[flow]  (rt.east) -- (f2.west);
\node[find] at (10.8,4.1) {L3\ \ route $\Leftrightarrow$ \textsc{Missing}; class ranges overlap 0.00\%};

\node[srcbox] (cf)   at (0,2.5)   {23-row case file\\ {\scriptsize splits \textsc{Conflict} / \textsc{Temporal};}\\ {\scriptsize no recorded rule}};
\node[box]    (wb)   at (4.1,2.5) {written back\\ {\scriptsize under a measurement name}};
\node[box]    (f3)   at (8.2,2.5) {\texttt{timing\_risk}\\ {\scriptsize nominally derived from $|\Delta t|$}};
\draw[cflow] (cf.east) -- (wb.west);
\draw[cflow] (wb.east) -- (f3.west);
\node[find] at (10.8,2.5) {L4\ \ no generating rule recorded\\
                           L5\ \ each stored value maps to one state; not $|\Delta t|$};

\node[box] (est) at (14.2,0.8) {estimator $f_R$, policy $G(x)$\ \ $\rightarrow$\ \ AUROC 1.00\\
   {\scriptsize 0/23 unsafe accepted; 294/294 reliable automated}};
\coordinate (bus) at (10.4,0.8);
\draw[flow] (f1.east) -- (f1.east -| bus) -- (bus) -- (est.west);
\draw[flow] (f2.east) -- (f2.east -| bus);
\draw[flow] (f3.east) -- (f3.east -| bus);
\coordinate (ebus) at (10.65,1.9);
\draw[eval] (lab.east) -- (lab.east -| ebus) -- (ebus) -| (est.north);
\node[gnote, anchor=west] at (10.8,1.9) {evaluated against};

\draw[disj, dashed, semithick] (-1.9,-0.15) -- (17.3,-0.15);
\node[dnote, anchor=west] at (-1.7,0.12) {provenance boundary: report annotation uses neither $b$ nor the case file};

\node[srcbox] (rp)  at (0,-1.3)    {radiology report};
\node[dbox]   (ann) at (4.1,-1.3)  {open-weight annotators\\ {\scriptsize 10 samples per case}};
\node[dbox]   (rub) at (8.2,-1.3)  {edema category under a\\ pre-specified rubric};
\node[dbox]   (kap) at (14.2,-1.3) {vs.\ accept rule: mean AUROC 0.573 ($n{=}935$, 7 models)\\
   {\scriptsize three-way $\kappa$ $-0.071$ to $0.121$ ($n{=}23$, 5 models)}};
\draw[dflow] (rp.east) -- (ann.west);
\draw[dflow] (ann.east) -- (rub.west);
\draw[dflow] (rub.east) -- (kap.west);
\draw[eval] (est.south) -- (kap.north);

\begin{scope}[font=\scriptsize]
\draw[cflow] (-1.6,9.0) -- (-0.8,9.0); \node[anchor=west] at (-0.7,9.0) {label information enters the features};
\draw[flow]  (5.0,9.0) -- (5.8,9.0);   \node[anchor=west] at (5.9,9.0) {data flow};
\draw[ident] (7.8,9.0) -- (8.6,9.0);   \node[anchor=west] at (8.7,9.0) {identity};
\draw[eval]  (10.3,9.0) -- (11.1,9.0); \node[anchor=west] at (11.2,9.0) {evaluation};
\end{scope}
\end{tikzpicture}%
  }}
\end{figure}

\section{Introduction}
\label{sec:intro}

When clinical decision-support systems route cases between automated
decisions and human review, they require more than accurate
predictions. They must also assess whether the supporting evidence is
reliable, recent, and consistent. When direct annotations of evidence
reliability are unavailable, benchmark developers may define labels
using rule-based proxies. For example, a benchmark may threshold a
laboratory measurement and treat disagreement with an imaging finding
as a proxy for unreliable evidence. This approach is transparent,
inexpensive, and reproducible, but it creates an evaluation risk when
the supplied features retain the information used to construct the
labels.

We examined this setting through a multimodal benchmark that we
constructed by linking chest radiographs from MIMIC-CXR with laboratory
measurements from MIMIC-IV. We matched a cohort of edema-labeled
radiographs to the nearest NT-proBNP measurement. Following clinical
guidelines for acute heart failure \citep{mcdonagh2021esc}, values below
the rule-out threshold of $300$\,pg/mL served as a proxy for possible
discordance with the imaging finding, rather than an adjudicated
clinical contradiction. By design, missing or distant measurements were to represent absent or
stale evidence; the \textsc{Temporal} category itself was assigned from
a case file (\sectionref{sec:layer5}). We then trained an estimator over image,
laboratory, and timing features to recover these categories, with the
expectation that it would learn clinical relationships beyond the
labeling rule.

The benchmark achieved a cross-validated, rule-defined unsafe-detection
AUROC of $1.00$, automation of all $294$ rule-reliable studies, and
acceptance of none of the $23$ rule-unsafe studies. A retrospective
audit, however, demonstrated that these headline outcomes could be
reproduced by deterministic rules operating on the supplied features,
without fitting any parameters. The core failure lay in benchmark
design: the inputs retained the information used to define the labels,
so successful label recovery was misinterpreted as evidence that the
model assessed clinical reliability. The benchmark had not been
published; this paper presents both its construction and the subsequent
audit.

The underlying condition is straightforward. When a label $Y = g(Z)$ is
defined by a rule over clinical evidence $Z$, and the evaluated features
retain enough information to reconstruct $g(Z)$, high predictive
performance can reflect rule recovery alone. Cross-validation on data
generated by the same construction does not, by itself, establish the
clinical validity of the construct that $Y$ represents. Twelve checks
applied during development, including feature ablation, label
permutation, and a name-based leakage audit, did not resolve this
distinction (\sectionref{sec:discussion}). Validation therefore requires
at least one endpoint drawn from evidence the labeling rule does not
read.

The audit identifies three distinct mechanisms. First, \emph{direct
target recoverability} (L1, L2) occurs when supplied laboratory features
logically determine the label. Second, \emph{processing-route leakage}
(L3) occurs when the image-processing route depends on
laboratory-measurement availability, encoding label information into
features presented as image evidence. Third, \emph{categorical
write-back} (L4, L5) occurs when a case-level category assignment with
no recorded generating procedure enters the feature matrix under the
name of a timing measurement. These mechanisms require distinct checks
because they introduce label information through different stages of
the pipeline.

\paragraph{Contributions.}
\textbf{(1) Anatomy and diagnostics.} We trace each headline result to
the construction behind it (L1--L5, \figureref{fig:provenance}), show
that removing explicit indicator columns does not repair target
recoverability from a shared measurement (\sectionref{sec:identities}),
and evaluate one practical diagnostic per mechanism: target
reconstruction, a uniform-route control, and distinct-value analysis. We
identify three warning signs visible in reported results alone, exact
cross-validation seed invariance among them (\sectionref{sec:diagnostic}),
and we explain why development checks such as label permutation and
name-based audits did not establish information provenance
(\sectionref{sec:discussion}).

\textbf{(2) Public and external benchmarks.} Evaluated across four
public benchmarks (NHANES, MIMIC-IV AKI, VitalDB, and PhysioNet 2019
sepsis), the diagnostics provide a three-tier account of when
rule-defined labels are recoverable from input features. On a published
emergency-department benchmark, an audit finds none of these
constructions, while controlled leak injections delineate what the
diagnostics detect and what they miss (\sectionref{sec:public}).

\textbf{(3) Sensitivity analysis on report-based evidence.} In a
separately sampled cohort of $935$ studies assembled under a
pre-specified protocol, the report-derived edema category predicts the
binary rule-based acceptance decision with a mean AUROC of $0.573$ across seven
open-weight model annotators, while the three-way policy actions show no detectable agreement beyond
chance with the report-derived actions on the original $23$ cases
(\sectionref{sec:collapse}). This descriptive analysis separates rule
recovery from agreement with report-based evidence; it establishes no
clinical gold standard.

\section{Related work}
\label{sec:related}

\paragraph{Leakage, shortcuts, and circularity.}
Leakage has a standard taxonomy \citep{kaufman2012leakage} and has been
documented across hundreds of published papers, a record that motivated
the REFORMS reporting standards \citep{kapoor2024reforms}. In healthcare
it is now a signaling question in risk-of-bias tools such as PROBAST+AI
\citep{moons2025probastai}, and \citet{davis2024framework} formalize its
domain-specific forms. Shortcut learning \citep{geirhos2020shortcut},
with vivid instances in medical imaging \citep{zech2018confounding,
roberts2021common}, is the nearest machine-learning concept. Our case
is a specific form of it: the model does not discover an unintended
correlate of an independently defined label; the label is itself
recoverable from the supplied features. The closest relatives predate
machine learning. \emph{Incorporation bias} arises when the index test
contributes to its own reference standard
\citep{ransohoff1978problems, worster2008incorporation}, and
\emph{circular analysis} in systems neuroscience
\citep{kriegeskorte2009circular} is a different mechanism with the same
consequence: an apparent result that the analysis itself produced.

\paragraph{Rule-defined labels in clinical machine learning.}
The shared-measurement form is known. \citet{schamoni2019noncircular}
call using the criteria that define a sepsis label as predictor features
``inherently circular'' and construct an independent label from daily
physician assessments; our report-derived endpoint
(\sectionref{sec:collapse}) serves the same purpose at a lower
evidential level. \citet{hagmann2023validity} show that a model trained
on such data learns only to reconstruct the definition and report,
following the review of \citet{moor2021early}, that 21 of 22
machine-learning studies of sepsis prediction define labels by rules
such as Sepsis-3 while including the defining measurements as features.
Their analysis concerns the relation between defining measurements and
the label; this paper additionally traces how label information enters
a multimodal pipeline through processing routes and feature generation,
and shows that recoverability depends on whether the features retain
the defining inputs at the time the rule reads them
(\sectionref{sec:public}). The Hypotension Prediction Index is
validated against a blood-pressure-threshold label with current blood
pressure among its predictors \citep{enevoldsen2022hpi}.

\paragraph{Proxy labels and construct validity.}
A proxy label can measure something other than the construct it stands
for \citep{obermeyer2019dissecting}, and \citet{jacobs2021measurement}
frame such mismatches as questions of construct validity. Benchmarks can
claim more generality than their construction supports
\citep{raji2021everything}, and label errors alone reorder model
rankings \citep{northcutt2021pervasive}. We examine one threat to construct
validity in that sense: whether apparent performance reflects recovery
of the labeling rule rather than agreement with separately assessed
evidence.

\section{The benchmark}
\label{sec:benchmark}

\paragraph{Cohort and labels.}
The evaluation cohort comprises the earliest CheXpert-edema-positive
\citep{irvin2019chexpert} MIMIC-CXR study for each of $935$ unique
subjects. Each study was matched to the nearest NT-proBNP measurement
in MIMIC-IV within seven days before or after the index study
($\pm168$\,h). This matching yielded $317$ matched and $618$ unmatched
studies. Restricting each subject to a single index study ensures that
no patient appears in multiple cross-validation folds
(\appendixref{app:protocol}).

With $b$ denoting the NT-proBNP measurement in pg/mL\footnote{The analyte is NT-proBNP (MIMIC-IV
\texttt{itemid}~50963, LOINC 33762-6); values derive from a single item
identifier with uniform units. Variable names in the codebase and
subsequent tables retain the historical prefix \texttt{bnp\_}.} and
$\tau=300$\,pg/mL the guideline threshold \citep{mcdonagh2021esc}, each
study receives a four-state reliability label: studies without a
matched measurement are labeled \textsc{Missing} ($n{=}618$); studies
with $b \ge \tau$ are labeled \textsc{Reliable} under the benchmark rule
($n{=}294$); and studies with $b < \tau$ ($n{=}23$) are partitioned into
\textsc{Conflict} ($n{=}16$) and \textsc{Temporal} ($n{=}7$). This final
split comes from a $23$-row case-assignment table with no recorded
generating procedure. The
rule-defined binary endpoint $b < \tau$ is denoted \textsc{unsafe},
representing a benchmark construct rather than a clinically adjudicated
safety outcome.

\paragraph{Estimator and policy.}
Image features come from a DenseNet-121 model \citep{huang2017densely}
that provides an edema probability $p_{\text{edema}}$ and an image
confidence score, the latter $|2p_{\text{edema}}-1|$, a deterministic
transform of the former on both routes; stored predictions are used
where available, and missing entries default to inference via
TorchXRayVision
\citep{cohen2022torchxrayvision}. The surviving records indicate that
the stored model was trained by us on a development pool of $1{,}299$
radiographs from the $317$ matched subjects, all carrying CheXpert
edema $=1$, split at the subject level into $253$ training and $64$
validation subjects. The saved prediction table includes the training
subjects, so these predictions were not generated out of fold with
respect to image-model training. Cross-validation of the downstream
estimator does not remove this overlap. The training script
and the initialization checkpoint are not preserved, and the surviving
records do not state the training objective or the source of negative
examples, so the training cannot be described beyond this.

The reliability estimator $f_R$ is a multinomial logistic regression
with within-fold standardization, taking the two image features and
seven NT-proBNP, timing and missingness features to predict the
state label. It is trained and cross-validated (stratified five-fold)
on the $317$ matched studies alone, where \textsc{Missing} does not
occur, so three of the four states are present; the binary unsafe score
$1-\hat{P}(\textsc{Reliable})$ is evaluated on the same $317$
(\appendixref{app:config}). The $618$ unmatched studies enter the
image-only comparison of \sectionref{sec:layer3} and the
development-time four-class sensitivity sweeps of
\sectionref{sec:diagnostic}. A policy $G(x)$ applies a fixed acceptance
rule; for the $23$ unsafe cases, review actions (\textsc{escalate},
\textsc{recheck\_timing}, \textsc{uncertain\_review}) are read directly
from the case-assignment file (\appendixref{app:curated}).

\paragraph{Headline results.}
Under this configuration, the benchmark reported a cross-validated
unsafe-detection AUROC of $1.00$, automation of all $294$ rule-reliable
studies, and zero unsafe accepts ($0/23$). Twelve development and
robustness checks were reported as passing, including feature ablation,
label permutation, threshold sensitivity, and a name-based leakage audit
(the full list is in \appendixref{app:config}). The following sections
examine what these results measured and why the checks did not expose
the underlying construction.

\section{Why the benchmark is perfect by construction}
\label{sec:identities}

Three construction mechanisms (L1--L5, \figureref{fig:provenance})
lie behind the reported results. The first drives the headline
endpoint; the second enters the feature the benchmark presents as
independent image evidence; the third supplies the one distinction the
rule cannot. We examine these mechanisms through exact label--feature
relationships, inspection of the construction pipeline, and controlled
re-evaluation. The code and aggregate audit records document
the reported identities and counts. Cohort matching can be re-derived
from the source data, but exact reproduction of analyses that use the
original case assignments requires the preserved case-level file, whose
generating procedure is unavailable and which is not redistributed.

\subsection{Direct target recoverability (L1, L2)}
\label{sec:target-recovery}

The binary unsafe label is $b<300$, while the feature matrix contains
$\mathds{1}[b\geq300]$. These are the same predicate, one negated, on
all $317$ NT-proBNP-matched studies. Using the complement of this
indicator as the unsafe score yields AUROC $1.0000$, as does the
nine-feature estimator across all $20$ repetitions of five-fold cross-validation. Likewise, the \textsc{Missing} class is
defined by NT-proBNP absence while the feature matrix contains the
corresponding missingness indicator.

The rule-derived component of the state label is equally direct. After
collapsing the separately assigned
\textsc{Conflict}-versus-\textsc{Temporal} distinction, a
zero-parameter lookup of the missingness and elevated-NT-proBNP
indicators recovers the resulting three-way component on all $935$
studies without error. Accuracy against this target establishes
successful rule recovery, not clinical validity.

Deleting the explicit indicator columns does not repair the benchmark:
unsafe-detection AUROC remains $1.0000$, because normalized NT-proBNP
still preserves the threshold predicate. The problem is not a stray
column but recoverable target information, the condition of
\sectionref{sec:intro}: cross-validation measures the recoverability of
$g(Z)$ rather than the validity of the clinical construct. The two are indistinguishable by
predictive performance, because they differ in how the data were
generated, not in what they contain.

\subsection{Processing-route leakage (L3)}
\label{sec:layer3}

The image features follow two processing routes. Studies with stored
predictions use the cohort-trained DenseNet of \sectionref{sec:benchmark},
whereas studies without them are scored by TorchXRayVision at build
time. Route selection is
determined by NT-proBNP availability and therefore coincides with the
\textsc{Missing} label. An estimator using only the two image features
reaches an accuracy exactly equal to the fraction of the cohort that is
\textsc{Missing} or \textsc{Reliable}: it recovers every study in those
two classes and none of the $23$ the benchmark exists to study.

Our encoder-sensitivity experiment had already scored the $317$ matched
studies with TorchXRayVision, so a uniform-encoder version of the full
cohort can be assembled without new inference. We use it to test
whether the observed class separation persists when all studies follow
the same processing route (\tableref{tab:layer3}).

\begin{table}[htbp]
\floatconts
  {tab:layer3}%
  {\caption{Uniform image scoring removes the apparent label signal
  ($n{=}935$). Overlap is the length of the intersection of the
  \textsc{Missing} and non-\textsc{Missing} value ranges divided by the
  overall value span.}}%
  {\setlength{\tabcolsep}{3pt}\small
   \begin{tabular}{lrr}
   \toprule
   & \textbf{Original} & \textbf{Uniform} \\
   \midrule
   $p_{\text{edema}}$ overlap & $0.00\%$ & $\mathbf{98.65\%}$ \\
   img.\ confidence overlap & $0.00\%$ & $\mathbf{98.65\%}$ \\
   image-only CV accuracy & $0.9754$ & $\mathbf{0.6610}$ \\
   majority baseline & $0.6610$ & $0.6610$ \\
   \bottomrule
   \end{tabular}}
\end{table}

The separation does not persist. Under one encoder the ranges overlap almost
completely, accuracy falls to the majority baseline to four decimal
places, and the out-of-fold predictions are the constant
\textsc{Missing}. Together with the alignment between route selection
and measurement availability, this result supports processing-route
leakage as the explanation for the original separation. The artifact
does not arise in the cohort of $317$ matched studies, where every study took the
stored-prediction route.

\subsection{Categorical write-back (L4, L5)}
\label{sec:layer5}

The one distinction the lookup cannot reach is
\textsc{Conflict}-versus-\textsc{Temporal}: both classes occupy the
same cell of the two indicators. It comes instead from a stored
$23$-row case-specific assignment with no recorded generating
procedure, and the assignments are not fully recoverable by the tested
family of dual-threshold rules on NT-proBNP and timing offset: an
exhaustive search over rules placing one threshold on each reproduces
at best $17$ of the $23$ three-category assignments, and at best $18$
of $23$ when the target is the binary \textsc{Conflict}-versus-\textsc{Temporal}
split itself (\appendixref{app:curated}). The
file provides no rule for assigning a value to a case it does not list.
Run unchanged on $8{,}874$
further subjects, the pipeline yields $235$ conflicts and \emph{zero}
\textsc{Temporal} cases, not because timing mismatches stop occurring,
but because nothing assigns the category when the file has no entry.

The estimator nonetheless recovers the distinction, because the
assignment was written back into the feature matrix. A column named
\texttt{timing\_risk} has two construction branches
(\appendixref{app:config}); where a stored temporal score exists it
reads a value the taxonomy module derives from the category itself,
rather than from the matching offset its name describes. On this cohort
that branch is active, so the column takes one distinct value per
case-file category (\tableref{tab:timingrisk}). It is the
case-file category in float form, with $0.15$ marking the $294$ studies
the file does not cover, which is why \textsc{Conflict} occupies two of
the four values.

\begin{table}[htbp]
\floatconts
  {tab:timingrisk}%
  {\caption{\texttt{timing\_risk} against the state label on the $317$
   matched studies, a cohort that excludes \textsc{Missing} by
   construction. Each value maps to a single state label; $0.15$ marks
   studies not covered by the case-assignment file
   (\appendixref{app:curated}).}}%
  {\setlength{\tabcolsep}{5pt}\small
   \begin{tabular}{lrrr}
   \toprule
   \textbf{\texttt{timing\_risk}} & \textsc{Reliable} &
   \textsc{Conflict} & \textsc{Temporal} \\
   \midrule
   $0.15$ & $\mathbf{294}$ & $0$ & $0$ \\
   $0.45$ & $0$ & $\mathbf{6}$ & $0$ \\
   $0.60$ & $0$ & $\mathbf{10}$ & $0$ \\
   $0.75$ & $0$ & $0$ & $\mathbf{7}$ \\
   \bottomrule
   \end{tabular}}
\end{table}

This mechanism is the case assignment itself written back: a per-case
decision with no recorded rule behind it entered the feature matrix
under a name that promises a measurement, and the model read it back. The
name-based leakage audit run during development did not reveal it
(\sectionref{sec:discussion}).
Cross-tabulating its distinct values against the labels exposes the
deterministic correspondence; inspection of the construction code
identifies its source.

\subsection{The policy headline follows from the same construction}
\label{sec:policy}

The policy reports automation of $294/294$ rule-reliable studies and
acceptance of $0/23$ rule-unsafe studies. Zero unsafe accepts is
trivially achieved by accepting nothing, so the count is informative
only jointly with the automation rate; the one-column rule \emph{accept
iff} \texttt{bnp\_elevated} reproduces both exactly, including the
$92.7\%$ automation rate on the $317$ matched studies. The policy's remaining component is inert
here: its accept branch also requires $p_{\text{edema}}\geq0.5$, but
$p_{\text{edema}}$ on this cohort lies above $0.99$ throughout, so the
gate cannot change a single decision.

The AUROC of $1.00$ and the reported safety outcome therefore establish
that the pipeline can recover an NT-proBNP threshold from
NT-proBNP-derived features. Neither speaks to whether the system would
refuse to automate a case that is unsafe for a reason the label rule
does not encode, and that is the question a reader takes the number to
have answered.

\section{Warning signs visible in reported results}
\label{sec:diagnostic}

Establishing the mechanisms above required inspecting the
label-generation and feature-construction code. A complementary
question is whether the reported results themselves could have
prompted an audit. Three warning signs were present, and each was read
during development as evidence of model quality. None proves
circularity: easy tasks, constant predictions under class imbalance,
and coarse rounding can produce the same patterns. Each, however, points
to a specific check, reconstructing the target or inspecting a feature's
values and provenance, that would have exposed the construction.

\paragraph{Exact invariance across cross-validation splits.}
Changing the training and test partitions can change predictive
performance. Exact invariance across repeated partitions therefore
warrants attention, particularly when performance is perfect. We reran
the same estimator over $20$ repetitions of five-fold cross-validation
generated with different random seeds, holding the estimator configuration fixed, and
compared the original features with a version in which
\texttt{timing\_risk} is recomputed from its timing formula
(\tableref{tab:seeds}).

\begin{table}[htbp]
\floatconts
  {tab:seeds}%
  {\caption{Performance over $20$ repetitions of five-fold
  cross-validation, nine-feature estimator trained and evaluated on the
  $317$ matched studies, with \texttt{timing\_risk} as originally constructed and
  recomputed from its timing formula. Each repetition's result is its
  mean over the five folds; \emph{Spr.} is the maximum minus the
  minimum over repetitions; \emph{$=1$} counts repetitions whose
  score equals $1$ exactly. Bold marks a spread of exactly
  zero. In this cohort the rule-derived three-way state has two classes
  present and the four-state label three (\textsc{Missing} does not
  occur).}}%
  {\setlength{\tabcolsep}{3pt}\small
   \begin{tabular}{lrrr@{\hspace{10pt}}rrr}
   \toprule
   & \multicolumn{3}{c}{\textbf{Original}}
   & \multicolumn{3}{c}{\textbf{Formula}} \\
   \cmidrule(lr){2-4}\cmidrule(lr){5-7}
   \textbf{Endpoint} & \textbf{Mean} & \textbf{Spr.} & \textbf{$=1$}
                     & \textbf{Mean} & \textbf{Spr.} & \textbf{$=1$} \\
   \midrule
   unsafe AUROC
     & $1.0000$ & $\mathbf{0.0000}$ & $20/20$
     & $1.0000$ & $\mathbf{0.0000}$ & $20/20$ \\
   rule-derived three-way state accuracy
     & $1.0000$ & $\mathbf{0.0000}$ & $20/20$
     & $1.0000$ & $\mathbf{0.0000}$ & $20/20$ \\
   state accuracy (three states present)
     & $0.9998$ & $0.0032$ & $19/20$
     & $0.9727$ & $0.0159$ & $0/20$ \\
   \bottomrule
   \end{tabular}}
\end{table}

The unsafe AUROC and the accuracy of the rule-derived three-way state
remain exactly $1.0000$ in every repetition. State accuracy is
nearly invariant while \texttt{timing\_risk} retains the stored
category-derived values. Recomputing this feature from timing alone
reduces mean accuracy to $0.9727$, increases the spread, and leaves no
repetition with a mean state accuracy of $1.0000$. This controlled comparison links the near-perfect
state-classification performance to the categorical write-back of
\sectionref{sec:layer5}; the unchanged unsafe AUROC reflects the
separate shared-measurement identity of \sectionref{sec:target-recovery}.

Our project records had already captured this discrepancy. An early
evaluation on a feature matrix without the stored temporal score, so
that \texttt{timing\_risk} fell through to its timing formula, reached a
maximum state accuracy of $0.9811$ across seeds; a later evaluation on
the stored category-derived scores reproduced $1.0000$. The two results
came from different feature constructions, and the difference was not
investigated. Nonzero spread does not exclude target recoverability
either, since a fitted estimator may vary even when an exact
reconstruction rule exists; reporting unrounded variation across
repeated splits identifies results that warrant inspection.

\paragraph{Target-metric invariance across sensitivity analyses.}
A second warning appeared in the sensitivity analyses. The original
threshold sweep changed the threshold inside the NT-proBNP-gradient
feature, with the label and the indicator left at the original
$300$\,pg/mL, and moved four-class macro-F1, computed over all $935$
studies with \textsc{Missing} as a class (five folds, five seeds), from
$0.802$ to $0.718$. The window sweep re-derived the labels and moved the
same macro-F1 from $0.956$ to $0.779$ and the below-threshold count from
$10$ to $23$. Yet the unsafe AUROC on the matched studies remained
$1.000\pm0.000$ in both: in the first the label and its indicator were
never touched, and in the second they were re-derived together.

A finer sweep, run for this paper with the label and the
threshold-dependent features re-derived together at each cut-off
(\appendixref{app:config}), moves the unsafe count from $11$ at
$150$\,pg/mL to $38$ at $500$\,pg/mL; the elementwise label--feature
identity holds at all $36$ values, and the unsafe AUROC is exactly
$1.0000$ in every one of $20$ repetitions at each.

All three analyses preserved the label--indicator relationship: the
original threshold sweep left both unchanged, whereas the window sweep
and the fine threshold sweep re-derived them together. The unchanged
AUROC therefore reflects a family of constructed identities, not
robustness to an independently altered target.
The contrast with the moving companion metrics was visible in the
reported tables. During development the threshold analysis was recorded
under a heading asserting that the state label is \emph{not} a
threshold rule, and the window analysis concluded that the unsafe metrics ``remain
stable'': the invariance of the binary endpoint was read as evidence
about the four-state label, and its repetition as reassurance.

\paragraph{Single-feature saturation.}
Feature ablation supplied a third warning. \texttt{timing\_risk} alone
reached state accuracy $1.000$, matching the full model and exceeding a
larger feature subset that contained it. Ablations are usually read in
one direction, whether removing a feature reduces performance; the other
direction, whether a single feature already matches the complete model,
points at that feature's values and provenance. Adding features can also
reduce performance for ordinary statistical or optimization reasons, so
the pattern alone is not evidence of leakage.

During development the \texttt{timing\_risk} row was read as one
evidence axis performing well, and the surrounding ablation rows were
used to support the claim that reliability is multi-axis.
Cross-tabulating the feature's distinct values against the labels would
instead have exposed the deterministic correspondence shown in
\sectionref{sec:layer5}. The controls of \sectionref{sec:identities}
and the checklist in \appendixref{app:checklist} give the next steps
once a warning sign appears.

\section{A sensitivity endpoint disjoint from the label rule}
\label{sec:collapse}

The preceding analyses establish how the benchmark's targets can be
recovered from its inputs. We next ask whether its rule-defined
decisions are associated with evidence expressed in radiology reports,
using report-derived annotations from open-weight language models. This
is a descriptive sensitivity analysis, not a clinical reference
standard: no clinician supplied or adjudicated these operational labels.

\paragraph{Construction and annotation protocol.}
Each case is presented as report prose alone, without accompanying
structured laboratory values, timing metadata, taxonomy assignments, policy actions, or
patient identifiers. The annotator returns an asserted edema category
(\textsc{strong}, \textsc{mild}, or \textsc{unclear}), an alternative
finding if present, and whether the report compares against a prior
study; report-derived actions are assigned afterward by a rubric fixed
before annotation began. Open-weight models run locally with ten
temperature-sampled generations per case and modal aggregation
(\appendixref{app:annotation}); five met the pre-specified
output-validity criterion on the original $23$ cases and seven on the
separate $935$-study cohort. The separation from the benchmark is
procedural, not statistical: the annotations are constructed from
report text rather than from the inputs that generate the labels, which
implies neither independence from laboratory measurements nor that the
interpreting radiologists lacked clinical information. Selection on an
edema-positive CheXpert label also restricts the severity spectrum, with
an effect on the association that is not established.

\paragraph{Three-way action agreement on the original cases.}
On the original $23$ cases assigned to \textsc{Conflict} or
\textsc{Temporal}, the five qualifying annotators differ substantially
from each other, with a fourfold spread in the number of cases called
\textsc{strong}. Agreement between their report-derived actions and the
benchmark's three-way assignment is nevertheless low for all five:
Cohen's $\kappa$ ranges from $-0.071$ to $0.121$, and observed agreement
never exceeds $43.5\%$. Every $95\%$ interval includes zero
(\appendixref{app:intervals}), so these estimates provide no detectable
evidence of agreement beyond chance at this sample size; they do not
establish the absence of an association. Complementary agreement
measures (exact agreement, macro-F1, balanced accuracy) show the same
pattern (\appendixref{app:kappa}), so the low agreement is not solely
attributable to the behavior of $\kappa$ under skewed marginals. A shared bias across
model-based annotators remains possible.

\paragraph{A separate, larger annotation cohort.}
\label{sec:expanded}
To examine report-based evidence at a larger scale, we applied the same
cohort-selection rule to nine further MIMIC-CXR partitions. Among
$8{,}874$ further subjects this identified $235$ rule-defined conflict
cases, at matching and conflict rates within three percentage points of the
original partition. Annotating these together with $700$ studies
sampled from the accept arm (elevated NT-proBNP) of the same partitions
gives an annotation cohort of $935$ studies (\appendixref{app:protocol}).
This cohort shares no subject with the benchmark cohort; the equal
sample sizes are coincidental. The expansion protocol was specified
before annotation, and no new image inference was required.

On the $235$ conflict cases, agreement on the report-derived edema category
is Fleiss' $\kappa = 0.431$ among the five original annotators and
$0.530$ across all seven, computed on the $206$ and $199$ cases that
every annotator in the pool labeled (\appendixref{app:annotation}),
compared with $0.247$ among the five annotators on the original $23$
cases ($20$ complete). These comparisons involve different complete-case
subsets as well as different annotator pools, so changes in $\kappa$
cannot be attributed solely to annotator composition or report
uncertainty. These values describe
inter-annotator agreement, not clinical correctness.

Reports with an uncertain CheXpert edema label were excluded from the
main cohort and evaluated in a pre-specified sensitivity arm. For
every annotator, the proportion classified as \textsc{strong} was $12$
to $16$ percentage points lower in the $177$ additional \textsc{Conflict}
studies than in the $235$ main-cohort \textsc{Conflict} studies
(\appendixref{app:sens}).

\paragraph{Association with the binary rule-defined decision.}
The case-assignment file contains no entry for the annotation cohort,
and image features were not recomputed there. Consequently, neither the
full image-dependent policy nor its case-specific three-way actions can
be evaluated on these studies (\appendixref{app:limits}). The expanded
analysis therefore does not replace the original $n{=}23$ action
comparison.

What can be evaluated is the elevated-NT-proBNP indicator underlying the
policy's acceptance rule. We use the ordinally coded report-derived edema category to predict this
binary rule-defined decision. The protocol specified how an absent or a
weak association would be read before expanded-cohort annotation began.
Across the seven annotators, AUROC ranges from $0.507$ to $0.597$, with
an unweighted mean of $0.573$; the consensus label gives $0.597$
(per-annotator values in \appendixref{app:intervals}). Seven of the eight $95\%$ intervals, the seven
individual annotators and their consensus, exclude $0.5$
(\appendixref{app:intervals}). The result is a weak association in the
sampled cohort, not an absence of association.

The AUROCs of $1.00$ and $0.573$ come from different predictors and
different cohorts and are not a paired estimate of performance
degradation; together they show that recovering the rule and agreeing
with report-based evidence are distinct targets.

\section{Analyte substitution: creatinine}
\label{sec:recipe}

To test whether the mechanism is specific to NT-proBNP, we repeated the
construction with creatinine, without tuning the threshold or the
analysis to observed performance. The cohort and the laboratory-matching
procedure are retained and the same label--feature construction is
applied to creatinine; the task is binary and the feature set smaller,
so this is a replication of the construction, not of the full estimator.
Creatinine (\texttt{itemid}~50912) is matched by the same
nearest-within-$\pm168$\,h join, and a fixed cut-off of $1.5$\,mg/dL,
chosen as the rule threshold for this experiment and not as a diagnostic
criterion, defines the positive label ($115$ positive, $202$
negative). The estimator received $p_{\text{edema}}$, normalized
creatinine, the absolute matching offset, and an elevated-creatinine
indicator, and was evaluated as in \sectionref{sec:benchmark} over $20$
fold seeds (\tableref{tab:creatinine}). Four feature sets were
evaluated: the four features; the same without the indicator; the two
features that do not read the creatinine value, $p_{\text{edema}}$ and
the matching offset; and the matching offset alone. The third is a
control added for this paper with its expected reading fixed before the
run; the matching-offset-only analysis was added subsequently as a
supplementary control (\appendixref{app:config}).

\begin{table}[htbp]
\floatconts
  {tab:creatinine}%
  {\caption{The same construction on creatinine, $n{=}317$ ($115$
  positive). Ranges are over the $20$ repetitions, not confidence
  intervals; the threshold row is six discrete cut-offs at fold seed
  $42$ only. AUROCs are rounded for display; the exactly-$1$ counts use
  unrounded values.}}%
  {\setlength{\tabcolsep}{4pt}\small
   \begin{tabular}{lr}
   \toprule
   \textbf{Check} & \textbf{Result} \\
   \midrule
   label $=$ supplied indicator, elementwise & $\mathbf{317/317}$ \\
   AUROC, four features, mean over $20$ repetitions & $1.0000$ \\
   \quad spread over those repetitions & $0.0000$ \\
   \quad repetitions reaching exactly $1.0000$ & $20/20$ \\
   AUROC across thresholds $1.0$--$3.0$\,mg/dL & $1.0000$ \\
   AUROC without the indicator, mean over $20$ repetitions & $1.0000$ \\
   \quad repetitions reaching exactly $1.0000$ & $19/20$ \\
   \quad minimum over those repetitions & $0.9994$ \\
   AUROC without any creatinine value, mean over $20$ repetitions & $0.582$ \\
   \quad range over those repetitions & $0.548$--$0.605$ \\
   AUROC, matching offset alone, mean over $20$ repetitions & $0.599$ \\
   \quad range over those repetitions & $0.592$--$0.607$ \\
   \bottomrule
   \end{tabular}}
\end{table}

Dropping the indicator leaves AUROC at $1.0000$ in $19$ of $20$ repetitions
and $0.9994$ in the other, because normalized creatinine saturates at
the threshold and preserves the predicate on its own, exactly as
normalized NT-proBNP does in \sectionref{sec:target-recovery}. Removing
all creatinine-value-derived features leaves $p_{\text{edema}}$ and the
matching offset, with mean AUROC $0.582$ over the same $20$ partitions;
the offset alone gives $0.599$. These controls show limited
discrimination once the creatinine-value features are removed, and that
the perfect score depended on those inputs. The fall is not by itself
evidence of leakage, since removing a legitimate strong predictor also
lowers performance; the evidence for the construction remains the
elementwise identity in the first row of \tableref{tab:creatinine}. The
substitution shows that the
mechanism is not specific to NT-proBNP: it can recur wherever a
threshold-defined label is evaluated from features that retain the
corresponding threshold information. It does not establish how often
this construction occurs in published benchmarks, which would require
a survey.

\section{The same diagnostics on public benchmarks}
\label{sec:public}

We next evaluate the diagnostics beyond the original benchmark. On four
public clinical datasets we construct task variants, in framings taken
from the literature on each dataset, to examine how target
recoverability changes with the label definition, the measurements
available to the estimator, and the prediction window. We then audit a
published emergency-department benchmark as released
(\sectionref{sec:external}) and plant controlled leaks into it to
establish what the diagnostics detect and what they miss. The question
throughout is whether the diagnostics respond where the structure of
\sectionref{sec:identities} is present and stay quiet where it is not.

\paragraph{Tasks.}
NHANES 2021--2023 \citep{cdc2024nhanes}: diabetes labeled by HbA1c
$\geq 6.5\%$ alone (L-rule), by the common composite with self-report
and fasting glucose (L-composite), or by self-report, from survey
features with (F-full) or without (F-noglyc) the glycemic measurements.

MIMIC-IV v3.1 \citep{johnson2023mimiciv}: creatinine-based KDIGO acute
kidney injury \citep{khwaja2012kdigo}, retrospective (T-retro) or
predicted from the first $24$\,h (T-early), from laboratory aggregates
with or without creatinine (F-nocreat) and with within-stay trajectory
features (F-kdigo) or a lookback reaching seven days before admission
(F-kdigo+pre).

VitalDB \citep{lee2022vitaldb}: hypotension now (A-now)
or beginning within $5$ or $15$\,min (B, C), with or without
arterial-pressure features (F-noabp).

PhysioNet/CinC 2019 \citep{reyna2020physionet}: the released challenge label, which is
positive from six hours before Sepsis-3 onset onward and so includes
post-onset samples, with or without the SOFA-component variables
(F-noSOFA). Cohort sizes, label
rules and feature groups are specified in \appendixref{app:external}.

In every setting the estimator is a median-imputation, standardization
and logistic-regression pipeline with preprocessing fitted within each
training fold (\appendixref{app:external}), under five-fold
cross-validation repeated over $20$ fold seeds. Rule agreement is the agreement between the label and a
specified reconstruction rule evaluated on the available features. The
rule reproduces the full label definition where the features carry it
(HbA1c $\geq 6.5\%$; $60$\,s maximum of mean arterial pressure
$<65$\,mmHg; KDIGO on creatinine trajectories whose lookback reaches
seven days before admission) and otherwise an available component or
approximation (the HbA1c criterion alone for the composite diabetes
label; KDIGO on the within-stay creatinine trajectory for F-kdigo).
It is undefined for early-prediction targets and for the self-report
label, and is not reported when the rule's inputs are absent from the
feature set. Non-linear target prediction is the balanced accuracy of a
gradient-boosted tree ensemble predicting the label from the features,
fitted with balanced class weights and evaluated at its default cut-off
(\appendixref{app:external}).

\begin{table}[htbp]
\floatconts
  {tab:public}%
  {\caption{Diagnostics on four public benchmarks. \emph{rule}: agreement
   between the label and a specified reconstruction rule on the
   available features, the full definition where the features carry it
   and otherwise an available component (text);
   \emph{bal}: balanced accuracy of non-linear target prediction,
   class-weighted model at its default cut-off;
   \emph{sep}: feature whose class ranges are disjoint, if any. AUROC
   is the mean over $20$ fold seeds; no setting returned exactly zero
   spread.}}%
  {\small\setlength{\tabcolsep}{4pt}{%
   \begin{tabular}{llrrrrrl}
   \toprule
   \textbf{Data} & \textbf{Label $\times$ features} & $n$ & \textbf{prev.} &
   \textbf{rule} & \textbf{AUROC} & \textbf{bal} & \textbf{sep} \\
   \midrule
   \multicolumn{8}{l}{\emph{Tier 1: level rule, defining measurement among the features}} \\
   NHANES   & L-rule $\times$ F-full        & $5{,}767$  & $.125$ & $1.000$ & $.9998$ & $1.000$ & HbA1c \\
   VitalDB  & A-now $\times$ F-full         & $349{,}938$ & $.062$ & $1.000$ & $.9999$ & $.995$  & MAP max \\
   NHANES   & L-rule $\times$ F-noglyc      & $5{,}767$  & $.125$ & --      & $.843$  & $.694$  & -- \\
   VitalDB  & A-now $\times$ F-noabp        & $349{,}938$ & $.062$ & --      & $.640$  & $.583$  & -- \\
   \midrule
   \multicolumn{8}{l}{\emph{Tier 2: composite and trajectory rules, recoverable when the features cover the inputs}} \\
   MIMIC-IV & T-retro $\times$ F-full       & $63{,}226$ & $.265$ & --     & $.941$ & $.898$ & -- \\
   MIMIC-IV & T-retro $\times$ F-kdigo      & $63{,}226$ & $.265$ & $.948$ & $.942$ & $.918$ & -- \\
   MIMIC-IV & T-retro $\times$ F-kdigo+pre  & $63{,}226$ & $.265$ & $1.000$ & $.997$ & $1.000$ & --$^{\dagger}$ \\
   MIMIC-IV & T-retro $\times$ F-nocreat    & $63{,}226$ & $.265$ & --     & $.897$ & $.820$ & -- \\
   NHANES   & L-composite $\times$ F-full   & $5{,}767$  & $.182$ & $.943$ & $.964$ & $.902$ & -- \\
   NHANES   & L-composite $\times$ F-noglyc & $5{,}767$  & $.182$ & --     & $.841$ & $.729$ & -- \\
   NHANES   & L-selfreport $\times$ F-full (control) & $5{,}767$  & $.142$ & --     & $.938$ & $.849$ & -- \\
   \midrule
   \multicolumn{8}{l}{\emph{Tier 3: early prediction of a later event, or the released challenge label}} \\
   MIMIC-IV & T-early $\times$ F-full       & $53{,}133$ & $.134$ & -- & $.763$ & $.702$ & -- \\
   MIMIC-IV & T-early $\times$ F-nocreat    & $53{,}133$ & $.134$ & -- & $.754$ & $.695$ & -- \\
   VitalDB  & B-5min $\times$ F-full        & $328{,}291$ & $.071$ & -- & $.830$ & $.793$ & -- \\
   VitalDB  & B-5min $\times$ F-noabp       & $328{,}291$ & $.071$ & -- & $.590$ & $.560$ & -- \\
   VitalDB  & C-15min $\times$ F-full       & $328{,}291$ & $.156$ & -- & $.772$ & $.727$ & -- \\
   PhysioNet 2019 & SepsisLabel $\times$ F-full   & $197{,}876$ & $.014$ & -- & $.774$ & $.709$ & -- \\
   PhysioNet 2019 & SepsisLabel $\times$ F-noSOFA & $197{,}876$ & $.014$ & -- & $.774$ & $.711$ & -- \\
   \bottomrule
   \end{tabular}}
   \par\smallskip
   {\scriptsize $^{\dagger}$The KDIGO rule is a disjunction of two
    trajectory features, so no single feature separates the classes
    although the label is a deterministic function of two.\par}}
\end{table}

\paragraph{Three tiers.}
\tableref{tab:public} sorts into three tiers by how the rule reads the
features.

\emph{Tier 1: a level rule on a measurement the features contain.} The
NHANES HbA1c label and the current-hypotension label are exact
identities, with rule agreement $1.000$ and range separation on the
defining measurement; removing that measurement silences every alarm
and drops AUROC to $0.843$ and $0.640$. This is the L1/L2 structure of
\sectionref{sec:identities} on public data. Exact rule recoverability
does not guarantee perfect ranking by the fitted estimator: the logistic
model's AUROC stays a fraction below $1$ and varies slightly across
partitions, so exact seed invariance did not fire, while the
reconstruction and range checks identify the deterministic relationship,
as for the monotone-proxy mechanism M3 of \appendixref{app:simulation}.

\emph{Tier 2: composite and trajectory rules.} KDIGO compares a
creatinine value with the lowest value in a preceding window, which
order-free stay aggregates do not contain: a $300$-stay smoke test
showed that a falling creatinine satisfies maximum over minimum
$\geq 1.5$ without meeting KDIGO, and the expectation of an identity
was revised before the full run. Order-free stay aggregates alone (F-full) do not contain the rule's
inputs; with the within-stay trajectory features supplied (F-kdigo),
rule agreement is $0.948$ and AUROC moves little ($0.941$ to $0.942$).
The residual is the lookback: the rule reads creatinine measured up to
seven days before ICU admission. With the feature window extended to
cover it, agreement and balanced accuracy are both $1.000$; this
revision was made after the full run and is reported as post hoc. Range
separation does not fire because the rule is a disjunction of two
features, which is the limit of the single-feature check. The NHANES
composite label is partially recoverable ($0.943$) for a different
reason: treated diabetics with controlled HbA1c carry the label without
meeting the threshold, and the fasting-glucose criterion is a second
source; no per-case attribution was made. The self-report label, which no feature
defines, is the control row for that dataset.

\emph{Tier 3: early prediction.} Where the label is a later event, or
the released sepsis challenge label whose positive samples begin six
hours before onset and continue after it, no setting approaches an
identity: with the defining measurements present,
AUROCs range from $0.763$ to $0.830$, balanced accuracy at most $0.793$,
and no range separation in any setting. These are the framings the challenge
and product literature report. For VitalDB, negative future-event
labels indicate no detected onset under the available MAP coverage,
not verified event absence (\appendixref{app:external}). Removing the defining
measurements changes the kidney-injury and sepsis results little, while
removing the arterial-pressure features reduces five-minute hypotension
prediction substantially ($0.830$ to $0.590$) under the evaluated
feature sets and estimator, consistent with the concern of
\citet{enevoldsen2022hpi}.

Across these settings, recoverability depends on whether the feature
representation retains the measurements, temporal relationships, and
lookback information the label rule reads, a property of the task
construction rather than of the estimator. The identity audited in this
paper reappears in contemporaneous framings that also appear in the
literature, such as HbA1c-labeled diabetes classifiers and
retrospective kidney-injury labels, and not in the early-prediction
framings of the same datasets.

\subsection{External validation: public benchmarks and planted leaks}
\label{sec:external}

The four datasets above were framed by us. The MIMIC-IV-ED benchmark of
\citet{xie2022mimic4ed} is a complete published benchmark with released
code, three tasks (hospitalization, a critical outcome of in-hospital
death or ICU transfer within $12$\,h, and $72$\,h reattendance) and $64$
triage-time features ($67$ for reattendance). Its code was run
unmodified on MIMIC-IV v3.1 and MIMIC-IV-ED v2.2. On the official test
split ($83{,}605$ stays) the released logistic and gradient-boosted
models reproduce the six published AUROCs within $0.005$ (per-task
values in the supplementary audit results), although the newer MIMIC
releases yield fewer rows than published ($418{,}025$ against
$441{,}437$).

Six checks were then run on the released split: every field the label rules
read (admission identifier, date of death, ICU admission time, next
visit time) is absent from every feature list; the comorbidity windows
are past-only in code; seed spread is non-zero on every task; no feature
has disjoint class ranges; no feature maps every value onto one class;
missingness indicators alone reach AUROC $\leq 0.64$ and are removed by
the released imputation. Recovery of the label-defining
indicators from the features reaches at most a recovery AUROC of $0.907$ (in-hospital
death, prevalence $0.9\%$), reported as a continuous score. The audit
finds none of the targeted constructions; \tableref{tab:five} in
\appendixref{app:external} summarizes the five benchmarks.

\paragraph{Planted leaks.}
A benchmark on which nothing fires does not show that the diagnostics
would fire if something were there. Five leak types were therefore planted
into the released feature matrix, one at a time and in seven
configurations (three variants of the ICU-time column), each a real-data
version of a mechanism from \sectionref{sec:identities}, on a stratified
subsample of $60{,}000$ training rows per task with the same estimator
and $20$ fold seeds (\tableref{tab:planted}\ifshortbody, \appendixref{app:external}\fi). The expected signature of
each was written in the script header before the run.

\ifshortbody\else
\begin{table}[htbp]
\floatconts
  {tab:planted}%
  {\caption{Leaks planted into the MIMIC-IV-ED feature matrix.
   \emph{Fired}: which of the four diagnostic alarms fired. Three are
   strict: rule agreement exactly $1$, seed spread exactly $0$, disjoint
   single-feature class ranges. The fourth, a near-pure value mapping,
   is checked in sample on columns with at most $12$ distinct values:
   each value holding at least $1\%$ of rows maps to one class in at
   least $99\%$ of its rows. Baselines: hospitalization
   AUROC $.810$, critical $.870$.}}%
  {\footnotesize\setlength{\tabcolsep}{4pt}{%
   \begin{tabular}{@{}>{\raggedright\arraybackslash}p{4.2cm}>{\raggedright\arraybackslash}p{3.0cm}rr>{\raggedright\arraybackslash}p{3.9cm}>{\raggedright\arraybackslash}p{1.9cm}@{}}
   \toprule
   \textbf{Planted} & \textbf{Mechanism} & \textbf{AUROC} & \textbf{rule} & \textbf{Fired} & \textbf{Caught} \\
   \midrule
   hours to ICU, absence as sentinel; ICU-transfer target & shared measurement (L1/L2) & $.997$ & $1.000$ & rule agreement, range on that column & yes \\
   same column; composite critical target & shared measurement, disjunction & $.993$ & $.997$ & none & score only \\
   same column, absence imputed to median; critical target & shared measurement; median-imputed absence & $.871$ & $.068$ & none & no alarm \\
   temperature in $^\circ$C for positives, $^\circ$F for negatives; hospitalization target & processing route (L3) & $1.000$ & -- & zero spread, range & yes \\
   acuity $+0.5$ for positives; hospitalization target & categorical write-back (L4/L5) & $1.000$ & -- & zero spread, near-pure values & yes \\
   disposition $=$ admitted (real column); hospitalization target & near-synonym & $.944$ & $.893$ & none & score only \\
   comorbidities incl.\ current admission; hospitalization target & temporal leak & $.851$ & -- & none & \textbf{no} \\
   \bottomrule
   \end{tabular}}}
\end{table}
\fi

The four alarms of \tableref{tab:planted} are the alarm-level
readings of the mechanism-specific checks of \sectionref{sec:identities}
(rule agreement and range separation for reconstruction, the near-pure
mapping for the distinct-value check) together with the zero seed
spread of \sectionref{sec:diagnostic}; the checklist in
\appendixref{app:checklist} states them as five reporting items. The
three exact constructions are each caught by the diagnostic specific to
them: the shared-measurement identity by rule agreement and range
separation on the planted column, the processing route by zero seed
spread with range separation, the write-back by zero spread with a
near-pure value mapping and no range separation. Seed spread is not
zero for the shared-measurement identity ($0.0001$), as in Tier~1:
exact recoverability does not guarantee perfect ranking by the fitted
estimator.

Three of the alarms are strict and one allows a tolerance. Rule
agreement and seed spread use exact equality, range separation requires
disjoint class ranges, and the near-pure value mapping is defined in the
caption of \tableref{tab:planted}. Its restriction to low-cardinality
columns and well-supported values keeps a continuous feature with few
repeated values from satisfying it by accident, but it is an in-sample
cross-tabulation, not a held-out test, and it remains a screening
signal: under extreme class imbalance a column with no predictive value
can meet the $99\%$ condition, so it is read together with the baseline
class proportion and a source audit. Its false-alarm rate was not
evaluated in the simulation of \appendixref{app:simulation}, whose
alarms are seed spread, the two accuracy rules and range separation.
On the original benchmark's \texttt{timing\_risk} the mapping is exact
(\tableref{tab:timingrisk}).

Exact recoverability depends on both the target definition and the
encoding of absence. With sentinel-coded absence, the ICU-time column
exactly recovers the ICU-transfer target but not the composite
critical-outcome target; median imputation is a separate encoding
change that further lowers rule agreement (\tableref{tab:planted}).

Two leaks evade every alarm. The near-synonym raises AUROC from
$0.810$ to $0.944$ with rule agreement $0.893$. Including
current-admission diagnoses in the comorbidity flags, which the released
code is careful to exclude, raises hospitalization AUROC from $0.810$ to
$0.851$ without triggering any of the four alarms (spread
$0.0003$). A targeted provenance check identifies the violation: the
number of stays with no prior admission that carry a comorbidity flag
goes from $1$ to $8{,}853$ of $29{,}074$. Partial label copies behave
similarly: a binary feature equal to the hospitalization label with probability
$p$ and to its complement otherwise, drawn once per $p$ and held fixed
across the $20$ fold seeds, produces graded label-prediction balanced accuracies ($0.953$ at
$p=0.95$; \tableref{tab:strength}, \appendixref{app:external}) without
triggering any alarm at the tested probabilities below $1$. These
scores quantify recoverability but do not, by themselves, establish
whether the predictive information comes from an admissible source
(\appendixref{app:checklist}).

\paragraph{Status of these analyses.}
These analyses are exploratory: designs and expected outcomes were
written into the script headers before execution and each result file
records its script hash, but nothing was independently pre-registered,
and one expectation, the seven-day lookback behind the kidney-injury
identity, was revised after a full run and is reported as post hoc. The
leaky settings for NHANES, VitalDB and kidney injury are variants
constructed here from published practice and the planted leaks are
ours; no published benchmark is claimed to be wrong, and the audit found
none of the targeted constructions in the released MIMIC-IV-ED
benchmark (\appendixref{app:external}).

\section{Discussion}
\label{sec:discussion}

\paragraph{Why the twelve checks passed.}
All twelve were reported as passing before the circularity was
identified. Most perturbed the inputs, the representation, or the
evaluation population while leaving the label-generating process fixed,
and preserved the information the label rule reads. Label permutation
disrupted the association, but did not distinguish legitimate signal
from information introduced by the construction. The window sweep re-derived the labels and the corresponding features
together, and the threshold sweep changed only the gradient feature,
leaving the label and its indicator at the original threshold
(\sectionref{sec:diagnostic}).

The leakage audit failed in two ways. It was never applied to the
nine-feature set behind the headline, which contains two explicitly
forbidden columns. On the family it did inspect, it compared names
rather than information, so forbidden columns passed under permitted
equivalents (\texttt{missingness} and \texttt{bnp\_missing}; the raw
value and a monotone transform of it). The first is a coverage failure.
The second is a limitation of name-based audits in general, and
\texttt{timing\_risk} shows it from the other side: a name that
promises a measurement over a branch that encodes a category.

Label permutation dropped mean AUROC from $1.000$ to $0.494$,
apparently confirming that the model had found real structure. It had:
the authored label--feature relationship. A significant permutation
result can arise from either genuine predictive signal or a
deterministic label--feature construction; it establishes that
information is present, not where it came from.

\paragraph{Where the construction is not a defect.}
If the deliverable were the rule itself, an automated NT-proBNP gate,
recoverability would be the right measure and the identities above
correct behavior. The failure is one of construct validity: it arises
when that score is read as evidence reliability, a construct the rule
does not define.

\paragraph{What reaches provenance, and why it was missed.}
Three checks target the construction rather than its association:
reconstruction of every quantity the label rule reads from every
reported feature set, a control that recomputes suspect features through
one processing route, and a distinct-value cross-tabulation that catches
a category written back as a float. Spread across cross-validation
partitions beside every near-ceiling metric, with exact invariance
treated as an alarm, is the general warning. The synthetic experiments evaluate seed spread,
range separation and recovery scores and show them separating what
permutation and name-based auditing cannot
(\appendixref{app:simulation}); attribution to a construction mechanism
additionally requires source inspection and targeted controls
(\appendixref{app:checklist}). The report-grounded endpoint of
\sectionref{sec:collapse} reads evidence the rule does not. The
checklist in \appendixref{app:checklist} therefore
concerns audit coverage and rules of inference, not new metrics.

\paragraph{Limitations.}
The report-grounded endpoint bounds the action-level interpretation,
not the deterministic identities, which require no annotation. An
authoritative action endpoint would need credentialed clinicians
reading the same blinded reports, and the model annotators share
pretraining corpora and model lineage, so seven readers are not seven
independent ones. The three-way comparison cannot be enlarged beyond
the original $23$ cases (\sectionref{sec:collapse},
\appendixref{app:limits}). Identifying the image-route mechanism
required source code in addition to the released data; the
uniform-encoder control demonstrates its consequence but does not
independently reconstruct the route-selection logic. And the policy
audit reproduces the headline outcomes with a one-column rule rather
than rerunning the complete policy pipeline.

\section{Conclusion}
\label{sec:conclusion}

A benchmark we built reached an unsafe-detection AUROC of $1.00$ because
its features retained the NT-proBNP threshold its label rule reads,
and the same threshold indicator reproduces both policy counts; a
processing route selected by measurement availability accounts for the
apparent image-only separation, and a category written back as a
measurement for the remaining state distinctions. The
development checks did not establish provenance: the name-based audit
had incomplete coverage and relied on column names, while association
and stability results were read as evidence of validity; one
inexpensive diagnostic per mechanism
reaches the construction, with exact seed invariance as the warning
sign. On public data the same identity appears wherever a
threshold-defined label is evaluated from features that retain the
rule's inputs, and not in the early-prediction framings examined; in
the controlled leak-injection experiments, the alarms detect the tested
exact constructions but miss partial label copies and a temporal leak. The report-derived edema category in a separate cohort predicts the
binary rule-based acceptance decision with mean AUROC $0.573$:
recovering a rule and
agreeing with evidence the rule does not read are distinct targets, and
a rule-defined clinical label needs at least one endpoint of the second
kind.

\section*{Data and code availability}
This study uses MIMIC-CXR v2.0.0 \citep{johnson2019mimiccxr},
MIMIC-CXR-JPG v2.1.0 \citep{johnson2019mimiccxrjpg}, and MIMIC-IV v3.1
\citep{johnson2023mimiciv}, available to credentialed users through
PhysioNet. The external validation of \sectionref{sec:public} uses
NHANES 2021--2023 \citep{cdc2024nhanes}, VitalDB \citep{lee2022vitaldb},
the PhysioNet/CinC 2019 challenge data \citep{reyna2020physionet}, and
MIMIC-IV-ED v2.2 with the released benchmark code of
\citet{xie2022mimic4ed}. We redistribute no patient-level data, report
text, or images. All reported analyses were performed on the machine holding the
credentialed copy. The supplementary material will be released upon publication. It contains code for cohort reconstruction, label and
feature generation, model evaluation, diagnostic controls, annotation,
and the pre-specified cohort expansion. It also includes the recorded
environment and the open-weight checkpoint identifiers. The original
script that produced the stored $317$-study laboratory join is
unavailable. A replacement script re-derives that join from MIMIC-IV
and reproduces all $317$ stored values and time offsets exactly.

\section*{Ethics statement}
This study analyzed previously collected, de-identified datasets.
Access to the MIMIC datasets followed the PhysioNet credentialed-access
requirements. No participants were contacted, no interventions or
re-identification attempts were made, and no new patient data were
collected.

\section*{Statement on AI usage}
We used Claude (Anthropic), through Claude Code, to draft and revise
pipeline and analysis code, to run analyses, to check reported numbers
against stored result files, and to draft and revise manuscript text. We
used Codex (OpenAI) to review the manuscript and the analysis plans, and
ChatGPT (OpenAI) for advice on study planning. The first author used these tools and made
the decisions on study design, analyses and reporting with input from the
coauthors. The first author read and revised the full
manuscript, checked reported numbers against the stored result files, and
read the analysis code. No record survives
of how the $23$-row case-assignment file was produced, so we cannot
establish whether an AI tool was used to produce it. The open-weight
language models that annotated radiology reports are part of the study
method and are described in \appendixref{app:annotation}. The authors take
full responsibility for the content of this paper.

\bibliographystyle{preprint}
\bibliography{references}

\clearpage
\appendix

\section{The case-specific category assignment}
\label{app:curated}

The \textsc{Conflict}/\textsc{Temporal} split in the original cohort
comes from a file with no generating script and no recorded provenance.
Its prose is templated, every row in a category carrying the same
sentence with the NT-proBNP value and timing offset substituted in,
but the category assignments were not fully recovered by the tested
threshold-based rules on those two quantities. A rule that did recover
them would be a further layer of the circularity described in
\sectionref{sec:identities}; none of the tested rules does, and neither
can we call the assignment expert adjudication. We report what it is
not, and \sectionref{sec:layer5} rests on the structural point alone.

\begin{table}[htbp]
\floatconts
  {tab:catmap}%
  {\caption{How the file's categories become $G(x)$ decisions. The
   mapping is deterministic; the category assignment has no recorded
   generating procedure. File
   category strings are shown verbatim; the text refers to the third as
   clinical ambiguity.}}%
  {\setlength{\tabcolsep}{4pt}\small
   \begin{tabular}{ll}
   \toprule
   \textbf{Category} & \textbf{$G(x)$ decision} \\
   \midrule
   \texttt{borderline BNP}        & \textsc{uncertain\_review} \\
   \texttt{timing mismatch}       & \textsc{recheck\_timing} \\
   \texttt{true clinical ambiguity} & \textsc{escalate} \\
   \midrule
   (no entry; not a conflict) & \textsc{accept} \\
   \bottomrule
   \end{tabular}}
\end{table}

Empirically the map is exact (\tableref{tab:catmap}): all $6$ \textsc{borderline} cases become
\textsc{uncertain\_review}, all $7$ \textsc{timing mismatch} become
\textsc{recheck\_timing}, all $10$ \textsc{ambiguity} become
\textsc{escalate}, and the $294$ studies with no entry are all
\textsc{accept}.

\begin{table}[htbp]
\floatconts
  {tab:curated}%
  {\caption{Category assignment against the two quantities that could
   plausibly determine it. Ranges overlap in both columns.}}%
  {\setlength{\tabcolsep}{3pt}\scriptsize
   \begin{tabular}{lrrr}
   \toprule
   \textbf{Category} & \textbf{$n$} & \textbf{NT-proBNP (pg/mL)} &
   \textbf{$|\Delta t|$ (h)} \\
   \midrule
   borderline NT-proBNP      & $6$  & $203$--$273$ & $16.3$--$36.7$ \\
   timing mismatch     & $7$  & $108$--$240$ & $17.9$--$112.9$ \\
   clinical ambiguity  & $10$ & $12$--$187$  & $0.8$--$103.7$ \\
   \bottomrule
   \end{tabular}}
\end{table}

In \tableref{tab:curated} the NT-proBNP $240$ case assigned to
\textsc{timing mismatch} lies inside the
\textsc{borderline NT-proBNP} range, and the timing-offset ranges of
\textsc{timing mismatch} and \textsc{clinical ambiguity} overlap
without either containing the other. The $17/23$ result in \sectionref{sec:layer5} targets the file's three
categories; the $18/23$ result targets the binary
\textsc{Conflict}/\textsc{Temporal} split, which merges
\textsc{borderline} with \textsc{ambiguity}. Against that binary
target the one-threshold-each family reaches $18$ of $23$ ($26$
optimal pairs, four distinct missed sets), two thresholds on one
variable $20$, and a depth-two tree $22$, so the merged distinction is
not fully recovered either. The best three-category threshold rule is
also not unique: eleven threshold pairs reach $17$, and they disagree
about which six cases they miss. One
leaves all six \textsc{borderline NT-proBNP} cases wrong, another six
of the seven \textsc{timing mismatch} cases. Wider
families fit more of the $23$ points in sample (for the three
categories, two thresholds on one variable: $19$; a depth-two
axis-aligned tree: $20$), as any richer
family would; with $23$ points and no held-out case, a better in-sample
fit is not evidence that the assignment follows a rule.

\section{The uncertainty sensitivity arm}
\label{app:sens}

The cohort rule admits a study when the CheXpert label asserts
edema. Reports the labeler marked \emph{uncertain} were excluded from
the main analysis and pre-specified as a separate sensitivity arm, on the
reasoning that ``the report is unsure whether there is edema and NT-proBNP is
low'' describes one evidence stream absent rather than two in
disagreement. The sensitivity arm evaluates this rationale empirically.

Re-running the cohort rule with uncertain labels admitted yields $177$
\textsc{Conflict} studies that are not in the main cohort; these, and
only these, were annotated as the sensitivity arm, with the same seven
annotators and the same protocol. Their category distribution moves in
the predicted direction (shares pooled over the seven annotators, the
$235$ main-cohort conflicts against the $177$ added): \textsc{strong} falls
from $23.6\%$ to $9.5\%$ and \textsc{unclear} rises from $15.7\%$ to
$37.1\%$. For every annotator the proportion classified as \textsc{strong}
decreased, by $12$ to $16$ percentage points, including the annotator whose category
distribution is otherwise an outlier. The lower \textsc{strong} and
higher \textsc{unclear} proportions are consistent with the rationale
for analyzing uncertain-labeled studies separately; the arm remains a
sensitivity analysis.

Inter-annotator agreement on the edema category falls correspondingly, from
Fleiss' $\kappa = 0.530$ on the main-cohort conflicts to $0.301$ on the added ones ($199$ and $147$ complete cases). The decline is consistent with, though
not by itself proof of, a property of the material rather than of the
annotators: when a report hedges, readers of it
disagree more. Agreement on the competing finding moves the other way
($0.574 \rightarrow 0.628$).

The two arms are not nested. Every main-cohort subject is also in the
uncertain-admitting cohort, but admitting uncertain labels changes which
study is a subject's earliest edema-positive one: $54$ of the $235$
main-cohort conflict studies are not conflict studies there, their
subjects having been assigned an earlier, uncertain-labeled index study.
A selection rule phrased over report labels is sensitive to how that
labeler handles hedging, and an expansion that treats the two as
interchangeable would be comparing different populations.

\section{Annotation protocol details}
\label{app:annotation}

\paragraph{Prompt.}
The blinding is described in \sectionref{sec:collapse}; the template
itself presents the report under a \textsc{radiology report} heading and
asks for three fields as JSON: \texttt{report\_edema\_severity} (\textsc{strong} for definite,
moderate or severe edema; \textsc{mild} for mild, minimal, trace or
borderline; \textsc{unclear} where the report does not support edema or
an alternative dominates), \texttt{alternative\_explanation} (one of
\textsc{none}, \textsc{pleural effusion}, \textsc{pneumonia},
\textsc{atelectasis}, \textsc{low volume}, \textsc{other}) and
\texttt{timing\_issue\_noted} (whether the report compares to a prior
study). No action is requested. The full template is in the
supplementary material. The prompt sets no precedence between the
certainty and the severity words, so a report asserting definite mild
edema could fall under either heading; the field is an operational
report-based edema category, not a severity grade. The timing field is,
as the prompt itself says, a text-pattern question about comparison to
a prior study, not a judgment of timing mismatch, and the derived
actions below are rubric outputs, not clinical recommendations.

\paragraph{From fields to labels, actions and scores.}
An annotator's label for a field is the most frequent value among its
valid samples for the case, ties resolved in favor of the value
returned first; a case with no valid sample is dropped from that
annotator's denominator, which is why $n$ differs across annotators in
\tableref{tab:ci23} and \tableref{tab:ci935}. Fleiss' $\kappa$ is
computed on the cases with a valid label from every annotator in the
pool: $199$ of the $235$ conflict-arm cases for the seven annotators,
$206$ for the five original ones, and $147$ of the $177$
sensitivity-arm cases.

The derived action is a
fixed map from the edema category and the timing flag, registered before any
label was read: \textsc{strong} gives \textsc{escalate} whatever the
flag; \textsc{mild} gives \textsc{recheck\_timing} when a prior
comparison is noted and \textsc{uncertain\_review} otherwise;
\textsc{unclear} gives \textsc{uncertain\_review} either way.

The consensus label is the modal category for each field across the
qualifying annotators with a valid output for the case, ties going to
the first category in sort order. For the
association test of \sectionref{sec:expanded}, the category is coded
ordinally (\textsc{unclear} $0$, \textsc{mild} $1$, \textsc{strong}
$2$) and scored against the binary accept indicator by AUROC; the
companion $\kappa$ dichotomizes at \textsc{strong}; it is recorded in the supplementary result file and not in the tables here.

\paragraph{Inference.}
vLLM $0.17$, temperature $0.7$, top-$p$ $0.9$, seed $42$, ten samples per
case, $256$ maximum new tokens, on RTX 6000 Ada GPUs. Quantization as
distributed for each checkpoint (GPTQ-Int8 or AWQ where the name says
so, otherwise bf16). Inference ran on the machine holding the
credentialed data.

\begin{table}[htbp]
\floatconts
  {tab:annotators}%
  {\caption{Every annotator run, both cohorts. Parse rate is the mean
   number of the ten samples that returned a valid JSON object; the
   pre-specified threshold is $6/10$.}}%
  {\setlength{\tabcolsep}{3.5pt}\small
   \begin{tabular}{llrr}
   \toprule
   \textbf{Model} & \textbf{Size} & \textbf{$n{=}23$} & \textbf{$n{=}935$} \\
   \midrule
   Qwen2.5-72B-AWQ            & 72B  & ---   & $9.93$ \\
   Qwen2.5-32B-GPTQ-Int8      & 32B  & $10.0$ & $9.79$ \\
   Llama3-OpenBioLLM-8B       & 8B   & $9.9$  & $9.77$ \\
   gemma-2-9b-it              & 9B   & $9.5$  & $9.68$ \\
   llama-3.3-70B-AWQ          & 70B  & ---   & $9.49$ \\
   Qwen2.5-7B-Instruct        & 7B   & $8.8$  & $9.45$ \\
   Meta-Llama-3-8B-Instruct   & 8B   & $8.5$  & $8.54$ \\
   \midrule
   \multicolumn{4}{l}{\emph{below threshold, excluded, reported}} \\
   meditron-7b                & 7B   & $\mathbf{4.6}$ & ---   \\
   BioMistral-7B              & 7B   & $\mathbf{4.1}$ & ---   \\
   gpt-oss-120b               & 120B & ---   & $\mathbf{0.16}$ \\
   \bottomrule
   \end{tabular}}
\end{table}

\paragraph{Exclusions.}
Three of the ten models in \tableref{tab:annotators} fell below
threshold, each in a different way.
\texttt{meditron-7b} is a base checkpoint with no chat template; it also
answered \textsc{no} to the timing question on all $23$ cases, which is
degenerate independently of its parse rate. \texttt{BioMistral-7B}
followed the format inconsistently. \texttt{gpt-oss-120b} never
reaches the JSON at all in $90.7\%$ of completions: its reasoning
exhausts the $256$-token budget. Post-hoc re-parsing for the last valid
object recovers nothing. The risk was recorded in the protocol before the run, though
the mechanism we anticipated (reasoning \emph{preceding} a valid object)
is not the one that occurred. The first two are
medical-domain checkpoints, so the surviving pool is not selected for
domain specificity. The one surviving medical model is also the
annotator whose category distribution is the outlier.

\section{Interval estimates}
\label{app:intervals}

Bootstrap intervals throughout are percentile intervals from $2{,}000$
replicates, resampling \emph{cases} with replacement and recomputing
the statistic from scratch in each replicate. Each subject contributes
one index study, so case-level and subject-level resampling coincide.
For the $n{=}23$ three-way $\kappa$, the procedure checked each
replicate for a label set collapsing to a single class. Cohen's $\kappa$
is undefined when both label sets are constant in the same category,
which makes the expected agreement $1$; no replicate of the $2{,}000$
was undefined, and none collapsed on either side, for any annotator, so
every interval uses all $2{,}000$ replicates. The per-annotator AUROCs
are resampled within that annotator's valid cases
(\tableref{tab:ci935}). Fleiss' $\kappa$ is resampled from the $235$
conflict-arm cases, and the complete-case statistic is recomputed in
each replicate, so the complete-case count varies around $199$ across
replicates. No replicate lost a class.

\begin{table}[htbp]
\floatconts
  {tab:ci23}%
  {\caption{Original cohort, $n{=}23$: derived action versus the
   three-way $G(x)$, per annotator. \emph{strong} is the number of
   cases the annotator called \textsc{strong}. Denominators differ
   where samples failed to parse. Model names are shortened from
   \tableref{tab:annotators}.}}%
  {\setlength{\tabcolsep}{2pt}\scriptsize
   \begin{tabular}{lrrrrr}
   \toprule
   \textbf{Annotator} & \textbf{$n$} & \textbf{strong} &
   \textbf{Agree} & \textbf{$\kappa$} & \textbf{95\% CI} \\
   \midrule
   Qwen2.5-32B      & $23$ & $4$  & $30.4\%$ & $-0.003$ & $[-0.253,\ 0.256]$ \\
   Qwen2.5-7B       & $21$ & $7$  & $28.6\%$ & $-0.071$ & $[-0.368,\ 0.222]$ \\
   OpenBioLLM-8B    & $23$ & $12$ & $43.5\%$ & $0.121$  & $[-0.188,\ 0.409]$ \\
   gemma-2-9b       & $23$ & $5$  & $30.4\%$ & $-0.031$ & $[-0.270,\ 0.209]$ \\
   Llama-3-8B       & $22$ & $3$  & $27.3\%$ & $-0.054$ & $[-0.303,\ 0.200]$ \\
   \midrule
   \textbf{consensus} & $23$ & $5$ & $30.4\%$ & $\mathbf{-0.017}$ & $[-0.271,\ 0.254]$ \\
   \bottomrule
   \end{tabular}}
\end{table}

The widths in \tableref{tab:ci23} are the reason the main text argues
from the consistently low point estimates and their uncertainty rather
than from the magnitude of any one of them. No individual $\kappa$ there is distinguishable from zero;
what the table shows is that five model annotators who disagree with
each other about the cases nonetheless all give near-zero point
estimates against the policy.

\begin{table}[htbp]
\floatconts
  {tab:ci235}%
  {\caption{Annotation cohort, conflict arm ($235$ cases):
   inter-annotator agreement among seven annotators, computed on the
   $199$ cases every annotator labeled.}}%
  {\setlength{\tabcolsep}{4pt}\small
   \begin{tabular}{lrr}
   \toprule
   \textbf{Field} & \textbf{Fleiss' $\kappa$} & \textbf{95\% CI} \\
   \midrule
   edema category      & $0.530$ & $[0.468,\ 0.586]$ \\
   timing              & $0.613$ & $[0.547,\ 0.677]$ \\
   competing finding   & $0.574$ & $[0.525,\ 0.621]$ \\
   \bottomrule
   \end{tabular}}
\end{table}

Every interval in \tableref{tab:ci235} has a lower bound above $0.4$.
\tableref{tab:ci935} gives the association test of
\sectionref{sec:expanded} per annotator. The value $0.573$ in the main text
is the unweighted mean of the seven annotator-specific AUROCs, each
calculated on that annotator's valid cases; it is reported
descriptively without a confidence interval and is distinct from the
consensus AUROC. The outlier's is the one interval of eight that covers
$0.5$.

\begin{table}[htbp]
\floatconts
  {tab:ci935}%
  {\caption{Annotation cohort, $n{=}935$: ordinally coded
   report-derived edema category against the binary accept indicator,
   per annotator.
   $n$ is the number of studies with a valid label; the rest of the
   $935$ returned no valid sample. Percentile bootstrap, $2{,}000$
   replicates.}}%
  {\setlength{\tabcolsep}{4pt}\small
   \begin{tabular}{lrrr}
   \toprule
   \textbf{Annotator} & \textbf{$n$} & \textbf{AUROC} & \textbf{95\% CI} \\
   \midrule
   Qwen2.5-72B      & $934$ & $0.597$ & $[0.560,\ 0.635]$ \\
   Qwen2.5-32B      & $929$ & $0.595$ & $[0.558,\ 0.631]$ \\
   Qwen2.5-7B       & $913$ & $0.584$ & $[0.546,\ 0.623]$ \\
   Llama-3-8B       & $881$ & $0.581$ & $[0.545,\ 0.617]$ \\
   llama-3.3-70B    & $912$ & $0.575$ & $[0.540,\ 0.610]$ \\
   gemma-2-9b       & $931$ & $0.571$ & $[0.539,\ 0.602]$ \\
   OpenBioLLM-8B    & $935$ & $0.507$ & $[0.471,\ 0.544]$ \\
   \midrule
   mean of seven    & ---   & $0.573$ & --- \\
   \textbf{consensus} & $935$ & $\mathbf{0.597}$ & $[0.557,\ 0.633]$ \\
   \bottomrule
   \end{tabular}}
\end{table}
\FloatBarrier

\section{A checklist for rule-defined labels}
\label{app:checklist}

The reasoning behind these is in \sectionref{sec:discussion}; what
follows is the procedure, stated so it can be worked through rather than
agreed with.

\begin{enumerate}\itemsep4pt
\item \textbf{Recompute each banned column from the admitted ones.}
  List the columns the label rule reads. For each, fit a model predicting
  it from the feature set you intend to use. Report the recovery score
  as a continuous value beside the majority-class rate and the model's
  own AUROC. The classification-based recovery scores described here
  apply to binary targets; for a continuous source variable, specify
  whether the recovery target is its raw value or a label-defining
  predicate. Recovery near the ceiling means that label-defining
  information is recoverable from the feature set and warrants a
  provenance audit; recovery merely above chance does not, since
  legitimate features correlate with banned ones. Repeat for every
  feature set behind a reported number; ours passed on one family and
  was never run on the other.
\item \textbf{Report seed spread beside every near-ceiling metric.}
  Rerun cross-validation over $\ge 20$ seeds and print
  $\max - \min$ next to the mean. Investigate any headline whose spread
  is exactly zero. Where a sensitivity analysis is also available, check
  whether the target metric alone stays fixed while companion metrics
  move.
\item \textbf{Re-derive one suspect feature under a single processing
  route.} Identify any feature whose distribution differs by label class,
  find the branch that produced each class, recompute both under one
  branch, and rerun. A signal that disappears points to the branch;
  confirm it from the construction code, since a changed encoder can
  also alter a genuine signal.
\item \textbf{Count distinct values per feature and cross-tabulate
  against the label.} A feature taking a handful of values, each mapping
  onto one label class exactly or nearly so, is a candidate label written back into
  the feature matrix; a legitimate discrete predictor can look the same,
  so confirm the source in the construction code. Names will not reveal
  this and forbidden-column lists will not catch it; the value count
  surfaces it in one line (\sectionref{sec:layer5}).
\item \textbf{Name the evidence source behind each endpoint.} Write down,
  for every endpoint, which measurement it derives from. If no endpoint
  names a source the label rule does not read, the benchmark cannot
  distinguish agreement with its labels from agreement with evidence
  not used to construct the labels.
\end{enumerate}

On item 1: the earlier $0.95$ screen is withdrawn because it does not
separate legitimate predictability from leakage
(\appendixref{app:simulation}), and no replacement threshold is
selected on these data; an operating point, if one is wanted, has to be
chosen on development data separate from the benchmark under audit.
Report balanced accuracy from a class-weighted classifier at the
default cut-off, or report AUROC; an unweighted classifier at the
default cut-off may predict almost no positives on rare outcomes.

Two tests that do \emph{not} substitute for these: a label permutation
test, which \sectionref{sec:discussion} shows passes on a benchmark of
this kind, and a negative-control feature, which tests only the column
added and says nothing about the columns already present.

\paragraph{A known limitation: temporal leaks.} None of the four diagnostic
alarms run in the planted-leak experiment (rule agreement, seed spread,
single-feature range separation, near-pure value mapping) caught a temporal leak
planted into a public benchmark; the single-route control was not
applicable there. The leak, comorbidity flags that read the current
admission (\sectionref{sec:external}), raised AUROC by $0.04$ and
looked like ordinary learning. It was found only by a provenance
question asked of the data: can a stay with no prior admission carry a
history flag? Until a temporal-provenance diagnostic is available, item
5 has to be read as including the time at which each feature's source
was recorded, and a check of that kind has to be written for each
history window by hand.

\section{Is the low agreement a $\kappa$ artifact?}
\label{app:kappa}

Cohen's $\kappa$ is unstable under skewed marginals, so a near-zero value
alone is thin evidence for absence of relationship. Complementary views
agree with it
(\tableref{tab:cm23}, \tableref{tab:perm23}).

\begin{table}[htbp]
\floatconts
  {tab:cm23}%
  {\caption{Consensus against $G(x)$, $n{=}23$. Rows are $G(x)$.}}%
  {\setlength{\tabcolsep}{4pt}\small
   \begin{tabular}{lrrr}
   \toprule
   & \textbf{esc.} & \textbf{recheck} & \textbf{uncert.} \\
   \midrule
   escalate         & $2$ & $2$ & $6$ \\
   recheck\_timing  & $1$ & $4$ & $2$ \\
   uncertain\_review& $2$ & $3$ & $1$ \\
   \bottomrule
   \end{tabular}}
\end{table}

\begin{table}[htbp]
\floatconts
  {tab:perm23}%
  {\caption{Observed statistics against label permutation. \emph{Obs.}
   is the observed statistic; \emph{Perm.} its mean over $5{,}000$
   permutations of the consensus report-derived actions with the $G(x)$
   actions held fixed; $p$ is the one-sided upper-tail fraction of
   permutations whose statistic reaches the observed value, without a
   plus-one correction.}}%
  {\setlength{\tabcolsep}{4pt}\small
   \begin{tabular}{lrrr}
   \toprule
   \textbf{Statistic} & \textbf{Obs.} & \textbf{Perm.} & \textbf{$p$} \\
   \midrule
   exact agreement    & $0.304$  & $0.317$ & $0.632$ \\
   macro F1           & $0.300$  & $0.317$ & $0.631$ \\
   Cohen $\kappa$     & $-0.017$ & $0.002$ & $0.632$ \\
   balanced accuracy  & $0.313$  & ---     & ---     \\
   \bottomrule
   \end{tabular}}
\end{table}

Observed agreement sits marginally \emph{below} the permutation mean, and
the three statistics, one chance-corrected and two not, give the same
answer ($p$ between $0.631$ and $0.632$).

A permutation test is the right instrument here, and it is worth being
explicit about why that does not contradict
\sectionref{sec:discussion}. There, permutation could not detect a
constructive identity, because circularity is not on the chance side of
that null. Here the test asks whether agreement between the report-derived actions
and $G(x)$ exceeds that expected under random pairing with their
marginal distributions held fixed. The non-significant results provide
no detectable evidence of agreement beyond chance in these $23$ cases;
they do not establish independence or the absence of an association.

\section{Estimator and evaluation configuration}
\label{app:config}

The headline matched-cohort numbers of \sectionref{sec:benchmark} and
\sectionref{sec:identities} use the estimator and evaluation
configuration below. The image-only comparison of
\sectionref{sec:layer3} is the exception: it uses the same pipeline on
all $935$ studies with \textsc{Missing} as a class. Cohort assembly and
counts are in \appendixref{app:protocol}.

\paragraph{The twelve checks.}
Feature ablation, counterfactual stress testing, out-of-distribution
transfer, decision-cost sensitivity, a second clinical phenotype
(creatinine), encoder substitution, temporal-window sensitivity,
NT-proBNP-threshold sensitivity, a within-fold imputation control,
safety-error accounting, a label permutation test, and an explicit
name-based feature-leakage audit. Eight come from the robustness suite
and five from a separate sanity-check module, less one merge: the sanity
module's ablation ladder and the suite's feature ablation are counted
once. The module's
safety-error accounting restates the $0/23$ headline and \emph{is}
counted, as it was reported as an independent check. The permutation
test was run during development and again by us; it counts once.

\paragraph{Feature sets.}
The nine-feature set is \texttt{p\_edema}, \texttt{confidence},
\texttt{bnp\_norm}, \texttt{bnp\_grad}, \texttt{hours\_from\_study},
\texttt{hours\_abs}, \texttt{timing\_risk}, \texttt{missingness},
\texttt{bnp\_elevated}. The axis-grouped encoder used by the recorded
architecture adds three creatinine columns
(\texttt{creatinine\_norm}, \texttt{creatinine\_elevated},
\texttt{creatinine\_hours\_abs}) and three provenance columns
(\texttt{provenance\_risk}, \texttt{flag\_mismatch},
\texttt{temporal\_inconsistency}), for fifteen. Both contain
\texttt{bnp\_elevated} and \texttt{missingness}; both give unsafe AUROC
$1.00$ at the recorded seed.

\paragraph{Derived quantities.}
$\texttt{bnp\_norm} = \min(b/\tau,\,1)$ with $b$ filled to $0$ when
absent; $\texttt{bnp\_grad} = (1-\texttt{bnp\_norm}) \cdot
p_{\text{edema}}$; $\Delta t$ is the NT-proBNP \texttt{charttime} minus the study time in
hours, positive when the measurement follows the radiograph, and
$\texttt{hours\_from\_study} = \Delta t$ filled to $0$ when absent;
$\texttt{hours\_abs} = |\Delta t|$; $\texttt{timing\_risk}$ has two branches, $1 -
\texttt{temporal\_reliability\_score}$ where that column is present
and $1 - \exp(-|\Delta t| / 96)$ otherwise, and only the second is a
function of the matching offset (\sectionref{sec:layer5});
$\texttt{missingness} = \mathds{1}[b \text{ absent}]$;
$\texttt{bnp\_elevated} = \mathds{1}[b \geq \tau]$, filled to $0$ when
absent. All are row-wise deterministic maps, so their computation transfers no
information between training and test folds.

\paragraph{Creatinine substitution.}
Same $317$ studies and same estimator and evaluation. Creatinine
(\texttt{itemid}~50912) is matched by the same nearest-within-$\pm168$\,h
join; all $317$ studies have a value (range $0.40$--$14.60$\,mg/dL,
median $1.20$; largest retained offset $110.2$\,h), so no imputation
arises. The label is $\text{creatinine} \geq 1.5$\,mg/dL and the four
features are $p_{\text{edema}}$, $\min(\text{cr}/1.5,\,1)$, the
absolute matching offset in hours, and
$\mathds{1}[\text{cr} \geq 1.5]$; the estimator is the same pipeline
fitted to the binary label (\texttt{max\_iter=5000}). The threshold
sweep re-derives the label \emph{and} the two threshold-dependent
features at each of six cut-offs, $1.0$, $1.2$, $1.5$, $2.0$, $2.5$ and
$3.0$\,mg/dL, at fold seed $42$ only, moving the positive count from
$213$ at $1.0$\,mg/dL to $28$ at $3.0$\,mg/dL. The first run of this replication
read $p_{\text{edema}}$ from a cohort file that lacks the column, so
that column was constant zero; the rerun reported in
\tableref{tab:creatinine} merges the image model's probability, which
is nearly constant in this all-edema-positive cohort
(\appendixref{app:limits}); the identity, the threshold family and the
four-feature results were recomputed with it and are unchanged.
The control without creatinine-value features (the matching offset,
which comes from the measurement's timestamp, is retained) was added
for this paper with its reading fixed before the run; the
matching-offset-only control was added after that run, with the same
reading fixed before its own. The reading: a fall
would show dependence on the removed inputs, a retained association would show that the remaining
features carry information compatible with rule recovery, and a value
near $1$ would require a search for a residual encoding before any
conclusion.

\paragraph{Estimator.}
\texttt{Pipeline([StandardScaler(), LogisticRegression(max\_iter=2000,}
\texttt{random\_state=42)])}, multinomial over the three states present in the matched cohort,
scikit-learn defaults elsewhere: L2 penalty, $C{=}1.0$, \texttt{lbfgs},
no class weighting, no sample weighting. The MLP alternative
(\texttt{hidden=(32,16)}, ReLU, \texttt{max\_iter=500}, early stopping
at \texttt{validation\_fraction=0.15}) is reported as an ablation only;
it does not produce any headline number.

\paragraph{Evaluation.}
\texttt{StratifiedKFold(n\_splits=5, shuffle=True,}
\texttt{random\_state=$s$)}, stratified on the state label; the
estimator is fitted and scored on the $317$ matched studies, where
three of the four states occur.
State accuracy is the mean over folds. The unsafe score is
$1 - \hat{P}(\textsc{Reliable})$, the positive class is
$\textsc{Conflict} \cup \textsc{Temporal}$, and AUROC is the mean over
folds in which both classes are present. The recorded configuration is
$s = 42$; the seed sweep runs $s = 0,\dots,19$ with the estimator's own
\texttt{random\_state} held at $42$ throughout, so the only thing that
changes across the twenty runs is the partition of studies into folds.

\paragraph{Fine threshold sweep.}
Same $317$ studies. The threshold runs $\tau = 150, 160, \dots, 500$\,pg/mL
($36$ values). At each $\tau$ the label and the three threshold-dependent
features are re-derived together: $\textsc{unsafe}_\tau = \mathds{1}[b < \tau]$,
$\texttt{bnp\_elevated} = \mathds{1}[b \geq \tau]$,
$\texttt{bnp\_norm} = \min(b/\tau,\,1)$ and
$\texttt{bnp\_grad} = (1 - \texttt{bnp\_norm})\,p_{\text{edema}}$; the
other six of the nine features do not depend on $\tau$. The identity
check counts studies with $\textsc{unsafe}_\tau \neq 1 -
\texttt{bnp\_elevated}$.

By contrast, the original sensitivity analysis of \sectionref{sec:diagnostic}
recomputed only the gradient feature, with its own normalization,
$\texttt{bnp\_grad}_\lambda = [1 - \min(b/\lambda,\,1)]\,p_{\text{edema}}$
at $\lambda \in \{100, 300, 500, 900\}$\,pg/mL, while the label,
\texttt{bnp\_elevated} and the separate \texttt{bnp\_norm} column
stayed at $300$\,pg/mL.

Because the four-state label is defined only
at the original threshold, the estimator of the fine sweep is the same standardized
logistic regression fitted to the binary $\textsc{unsafe}_\tau$ label on
the nine features, with the fold generator's seed running
$0,\dots,19$. Without \texttt{bnp\_elevated}, the eight-feature mean
AUROC over the grid ranges from $0.956$ to $1.000$, so deleting the
indicator does not remove the recoverability at any $\tau$ either.

\section{Which diagnostic detects which failure}
\label{app:simulation}

On synthetic data the ground truth is known, so each diagnostic can be
scored against it. Four generating mechanisms, $n{=}900$ each: \textbf{M1}
carries genuine signal; \textbf{M2} supplies the label indicator as a
feature; \textbf{M3} removes that indicator but supplies the underlying
variable, from which the threshold is recoverable; \textbf{M4} assigns
labels at random and computes one feature by a different route per class.

\begin{table}[htbp]
\floatconts
  {tab:sim}%
  {\caption{Diagnostics against known failure modes. A diagnostic
   separates a mode only if it reads differently there than on M1.
   Columns are defined under ``How each column is computed'' below.}}%
  {\setlength{\tabcolsep}{7pt}\footnotesize
   \begin{tabular}{lrrrlrr}
   \toprule
   & \textbf{AUROC} & \textbf{spread} & \textbf{perm exc.} &
   \textbf{name} & \textbf{recon} & \textbf{range} \\
   \midrule
   M1 genuine        & $.9400$ & $.0050$ & $0/200$ & no  & $.877$ & $0$ \\
   M2 identity       & $1.000$ & $\mathbf{.0000}$ & $0/200$ & \textbf{yes} & $1.000$ & $\mathbf{1}$ \\
   M3 proxy          & $.9991$ & $.0012$ & $0/200$ & no  & $.992$ & $\mathbf{1}$ \\
   M4 route          & $1.000$ & $\mathbf{.0000}$ & $0/200$ & no  & $.869^{\ast}$ & $\mathbf{1}$ \\
   \bottomrule
   \end{tabular}%
   }
\end{table}

In \tableref{tab:sim}, \emph{perm exc.} is the number of the $200$
shuffled-label AUROCs reaching the observed value; bold marks an alarm
(zero spread, name hit, disjoint range; all strict); \emph{recon} is a
continuous score with no alarm threshold; and the starred M4 entry
reconstructs the auxiliary indicator $\mathds{1}[z \geq \tau]$, which
plays no part in M4's random label. Reading down the columns: none of the $200$
shuffled values reached
the observed value on any mechanism, including the genuine one, so
permutation separates nothing. The
name-based audit catches only M2, where the banned column appears under
its own name; M3, the twin-column case that defeated our own audit,
passes it. Seed spread catches M2 and M4 outright, both returning exactly
$0.0000$. Because the alarm stated in \sectionref{sec:diagnostic} is
exact zero spread, M3 does not trigger it despite its small spread of
$0.0012$.

Two caveats. The AUROC column appears to separate the failure modes only
because M1 was constructed at $0.94$; a genuinely near-ceiling task would
remove that separation, and AUROC is in any case the number being
fooled rather than a test of it. And M1's non-zero spread of $0.0050$ is
the positive control for the seed diagnostic: a real task at $0.94$ does
fluctuate, which is what makes exact zeros informative.

\paragraph{Generating equations.}
Let $z \sim \mathcal{N}(0,1)$ and $\tau = 1$, so the base rate of
$\mathds{1}[z \geq \tau]$ is about $16\%$; $n = 900$ per mechanism,
one draw at seed $42$. Write $\varepsilon_\sigma$ for independent
$\mathcal{N}(0,\sigma^2)$ noise.
\begin{itemize}\itemsep2pt
\item \textbf{M1 genuine.}
  $y = \mathds{1}[z + \varepsilon_{0.55} \geq \tau]$; features are two
  noisy observations $z + \varepsilon_{0.35}$ and one pure-noise column.
  The label depends on $z$ but is not a function of the features, which
  is what puts M1 at AUROC $0.94$ rather than at ceiling.
\item \textbf{M2 exact identity.} $y = \mathds{1}[z \geq \tau]$; the
  features are that indicator itself (named \texttt{z\_indicator}),
  noise, and $z + \varepsilon_{0.35}$.
\item \textbf{M3 monotone proxy.} Same label; the indicator is removed
  and raw $z$ supplied in its place.
\item \textbf{M4 route artifact.} $y \sim \text{Bernoulli}(0.5)$,
  sampled independently of $z$; one feature is drawn from
  $\mathcal{N}(5, 0.05^2)$ when $y{=}1$ and $\mathcal{N}(0, 0.05^2)$
  when $y{=}0$, so the two classes were measured by different routes;
  the other two features are noise and $z + \varepsilon_{0.35}$, which
  is why the auxiliary reconstruction is $0.869$ rather than chance.
\end{itemize}

\paragraph{How each column is computed.}
AUROC and seed spread use the same scaler-plus-logistic pipeline and
stratified five-fold splits as the main text, over seeds $0$--$19$.
\emph{perm exc.} is the number of the $200$ label shuffles whose mean
CV AUROC reaches the unshuffled value at seed $42$. \emph{name} asks
whether the string \texttt{z\_indicator} appears among the column
names, a deliberately literal stand-in for the forbidden-column audit
of \sectionref{sec:discussion}. \emph{recon} is five-fold CV balanced accuracy
of a gradient-boosted tree
(\texttt{HistGradientBoostingClassifier}, $120$ iterations, balanced
class weights, default cut-off, as in \sectionref{sec:public})
predicting the indicator $\mathds{1}[z \geq \tau]$ from the features
the model actually uses; this indicator is the label constituent for
M2 and M3, a correlate of the label for M1, and unrelated to the label
for M4. \emph{range} is $1$ if the value ranges of \emph{any} single
feature are disjoint between the two classes, the single-feature range
separation of the main text.

\paragraph{Diagnostic specificity.}
Range separation flags M2, M3 and M4 alike, since a perfect indicator,
a thresholded raw variable and a class-dependent route all separate the
classes without overlap. Reconstruction of the label constituent is
near its ceiling for M2 and M3 and responds to M3, which the seed alarm
misses. For M4 the column is not a label reconstruction, because M4's
label has no constituent; the simulation therefore does not by itself
localize a route artifact against a shared measurement, and in the
planted-leak experiment of \sectionref{sec:external} that distinction
comes from the pairing of alarms (zero spread with range separation for
the route, rule agreement with range separation for the shared
measurement) and from inspection of the construction. The reconstruction
threshold of an earlier version is examined over repeated draws next.

\paragraph{Specificity over repeated draws.}
A single draw cannot tell a false alarm from a true one.
\tableref{tab:specificity} repeats every mechanism $200$ times and adds
three genuine settings on which no alarm should fire: \textbf{G1}, a
near noise-free task (label and observation noise both $0.05$); \textbf{G2}, the M1
task with $\tau = 1.9$, about $3\%$ prevalence for the reconstruction
target $\mathds{1}[z \geq \tau]$ and $4.8\%$ for the noisy outcome
label; and \textbf{G3}, the
M1 task with features rounded to integers. Four alarms are scored:
exact zero seed spread; reconstruction accuracy above $0.95$, the rule
stated in an earlier version of this paper, scored on the unweighted
model that rule used; reconstruction balanced accuracy above $0.95$,
scored on the class-weighted model used everywhere else in this paper;
and disjoint single-feature ranges, the range-separation alarm.

\begin{table}[htbp]
\floatconts
  {tab:specificity}%
  {\caption{Alarm rates over $200$ draws per setting. G1--G3 are
   genuine tasks; M2--M4 are the failure modes of \tableref{tab:sim}.
   AUROC and reconstruction scores are means over draws; spread is the
   median over draws of the $20$-seed range. \emph{acc}: unweighted
   model, the withdrawn rule as stated; \emph{bal}: class-weighted
   model at its default cut-off. Alarm columns give the percentage of
   draws on which the alarm fired.}}%
  {\footnotesize\setlength{\tabcolsep}{6pt}{%
   \begin{tabular}{lrrrrrrrr}
   \toprule
   & & & \multicolumn{2}{c}{\textbf{recon}} & \multicolumn{4}{c}{\textbf{alarm rate (\%)}} \\
   \cmidrule(lr){4-5}\cmidrule(lr){6-9}
   & \textbf{AUROC} & \textbf{spread} & acc & bal & seed & acc$>$.95 & bal$>$.95 & range \\
   \midrule
   M1 genuine   & $.926$ & $.0050$ & $.944$ & $.903$ & $0$   & $22$  & $0$   & $0$ \\
   G1 easy      & $.999$ & $.0007$ & $.990$ & $.982$ & $0$   & $100$ & $100$ & $0$ \\
   G2 imbalance & $.956$ & $.0076$ & $.983$ & $.866$ & $0$   & $100$ & $1.5$ & $0$ \\
   G3 coarse    & $.914$ & $.0085$ & $.919$ & $.863$ & $0$   & $0$   & $0$   & $0$ \\
   \midrule
   M2 identity  & $1.000$ & $.0000$ & $1.000$ & $1.000$ & $100$ & $100$ & $100$ & $100$ \\
   M3 proxy     & $.999$  & $.0010$ & $.998$  & $.996$  & $0$   & $100$ & $100$ & $100$ \\
   M4 route     & $1.000$ & $.0000$ & $.923$  & $.860$  & $100$ & $0$   & $0$   & $100$ \\
   \bottomrule
   \end{tabular}}}
\end{table}

The seed-spread and range-separation alarms fire on no genuine draw and on every M2 and
M4 draw. M3 escapes the seed alarm on every draw: exact recoverability of the
label is not sufficient for exact invariance of a fitted estimator, so a
monotone proxy is caught by range separation and reconstruction, not by
seed invariance, and the abstract limits the seed alarm accordingly. The
$0.95$ accuracy rule is withdrawn. It fires on $22\%$ of M1 draws, on
every G1 draw, and on every G2 draw, where the majority class of the
reconstruction target alone reaches an accuracy of $0.97$. Balanced accuracy substantially reduces the imbalance
failure ($3$ of $200$ G2 draws) but still fires on every G1 draw, and
in these draws the reconstruction distributions of G1 ($0.963$--$0.999$)
and M3 ($0.984$--$1.000$) overlap, so no single threshold separates them
here: on G1
the label is nearly a deterministic function of the features because
the task is easy, on M3 because a feature is the label's constituent.
Reconstruction is therefore reported as a continuous score beside the
majority-class rate and the model's own AUROC, not as a verdict. A value
near $1$ indicates high empirical predictability of the specified recovery target from the evaluated features; whether
that is leakage or an easy task is a provenance question, answered by
the range and route checks and by the audit of where each feature came
from.

\section{External validation: additional tables}
\label{app:external}

The tables below belong to \sectionref{sec:public} and
\sectionref{sec:external}. The estimator, folds and diagnostics are
those of the main text.

\paragraph{Terminology for reconstruction.}
\tableref{tab:reconstruction-terms} distinguishes the quantities described
as reconstruction or recovery in this paper. BA denotes balanced accuracy,
the mean of sensitivity and specificity for a binary target; HGB denotes
\texttt{HistGradientBoostingClassifier}. A fitted recovery score measures
predictability, whereas rule agreement tests a specified deterministic
mapping; neither alone establishes the provenance of the input features.
The \emph{acc} column of \tableref{tab:specificity} is a fifth quantity,
plain accuracy of the unweighted recovery model, kept only to explain the
withdrawn $0.95$ rule; it is not a balanced accuracy.

\begin{table}[htbp]
\floatconts
  {tab:reconstruction-terms}%
  {\caption{Targets and metrics used for reconstruction and recovery.
   Scores with different targets or metrics are not interchangeable.}}%
  {\footnotesize\setlength{\tabcolsep}{4pt}%
   \renewcommand{\arraystretch}{1.15}%
   \begin{tabular}{@{}>{\raggedright\arraybackslash}p{2.7cm}>{\raggedright\arraybackslash}p{4.5cm}>{\raggedright\arraybackslash}p{3.3cm}>{\raggedright\arraybackslash}p{4.9cm}@{}}
   \toprule
   \textbf{Quantity} & \textbf{Target and input} & \textbf{Metric} & \textbf{Use and interpretation} \\
   \midrule
   Rule agreement & Label $y$ versus a specified rule applied to the stated features & Fraction of labels matched; no model fitting & Public tasks and planted leaks; exact agreement establishes recovery by that rule on the evaluated cases. \\
   Indicator reconstruction & $\mathds{1}[z\geq\tau]$ predicted from the simulation features & Cross-validated HGB BA & Simulation \emph{recon}: a label constituent for M2/M3, a correlate for M1, and an unrelated auxiliary target for M4. \\
   Label prediction & Label $y$ predicted from the evaluated feature set & HGB BA, with balanced class weights and default cut-off & Non-linear target prediction on public tasks and reconstruction scores for planted leaks. \\
   Recovery AUROC & The stated recovery target predicted from the evaluated features & AUROC of the recovery model's continuous score & Threshold-free recovery assessment; distinct from both BA and the downstream logistic estimator's AUROC. \\
   \bottomrule
   \end{tabular}}
\end{table}

\paragraph{Missing values.} In every public-data setting the logistic
estimator is a pipeline of median imputation, standardization and
logistic regression, with the imputer and scaler fitted on the training
folds only (\texttt{LogisticRegression(max\_iter=3000)}); the
gradient-boosted model behind the reconstruction and label-prediction
scores (\texttt{HistGradientBoostingClassifier}, $120$ iterations,
balanced class weights, \texttt{random\_state} $42$ on the public tasks
and $0$ on MIMIC-IV-ED) receives the unimputed features and handles
missing values natively, and on MIMIC-IV-ED both models read the
benchmark's released, already imputed matrix. Labels are computed from measured values: NHANES keeps
adults with a measured HbA1c and treats a missing fasting glucose as not
meeting that criterion; the KDIGO rule treats a missing creatinine
trajectory component as not met; VitalDB windows and labels are conditions over observed samples on a
$2$\,s grid rather than over full coverage (definitions under the task
below); PhysioNet uses the released \texttt{SepsisLabel}. Window summaries of an unobserved variable are
recorded as missing; the logistic pipeline imputes them, whereas the
gradient-boosted model handles them natively.

\paragraph{Task definitions.}
\textbf{NHANES} 2021--2023 \citep{cdc2024nhanes}: $5{,}767$ adults with
a measured HbA1c. Labels are HbA1c $\geq 6.5\%$ alone (L-rule, the
laboratory criterion of \citet{ada2024diagnosis}), the common composite
of self-reported diagnosis, HbA1c $\geq 6.5\%$ or fasting glucose $\geq
126$\,mg/dL (L-composite), and self-report alone. Features are
demographics, body measures, blood pressure, lipids, chemistry, smoking,
alcohol and activity, with (F-full) or without (F-noglyc) HbA1c, fasting
glucose and insulin.

\textbf{MIMIC-IV} v3.1 \citep{johnson2023mimiciv}: the first ICU stay of
each subject, $63{,}226$ stays. The label is creatinine-based KDIGO
stage $\geq 1$ \citep{khwaja2012kdigo}, a rise of $0.3$\,mg/dL within
$48$\,h or to $1.5$ times the lowest value within $7$ days, without the
urine-output criterion; vital signs are not used. Framings are
retrospective stay-level classification (T-retro) and early prediction
from the first $24$\,h of stays whose onset, if any, is later
(T-early, $53{,}133$ stays). Features are demographics plus first, last,
minimum, maximum, mean and count of $19$ laboratory items (F-full), the
same without creatinine (F-nocreat), with two within-stay creatinine
trajectory features added (F-kdigo), or with the trajectory lookback
allowed to reach $7$ days before admission, as studies with a
pre-admission baseline do (F-kdigo+pre).

\textbf{VitalDB} \citep{lee2022vitaldb}: $3{,}470$ adult cases with
invasive arterial pressure, one sample every $120$\,s ($349{,}938$
samples). Labels are mean arterial pressure below $65$\,mmHg at every observed
sample of the preceding $60$\,s (A-now), or, while not hypotensive now, an episode
beginning within $5$\,min (B) or $15$\,min (C); this is the structure of
the Hypotension Prediction Index \citep{hatib2018hpi,enevoldsen2022hpi}.

Cases were retained only if the resampled $2$\,s track contained at
least $300$ non-missing MAP values. Prediction times are sampled every
$120$\,s, starting $10$\,min after anesthesia onset and ending strictly
before $15$\,min prior to the recorded anesthesia end time. Both
prediction horizons therefore end before the recorded anesthesia end
time. The preceding $60$\,s window requires
at least $20$ valid MAP values on the $2$\,s grid, and A-now is positive
when all valid values in that window are below $65$\,mmHg, intervening
missing values allowed.

A future episode is a contiguous run of
non-missing MAP values below $65$\,mmHg lasting at least $60$\,s on the
grid; a missing or non-low value interrupts a run, and the onset is the
first grid point of a qualifying run, its duration assessed on the
available track and allowed to extend beyond the horizon. B and C
exclude A-now-positive samples and mark an onset in $(t, t+300\,\text{s}]$
and $(t, t+900\,\text{s}]$ respectively, so both tasks use the same
eligible samples.

No coverage criterion is applied to the future window: a negative label denotes no detected qualifying onset, not
confirmed absence under complete observation, and missing future MAP
values may prevent detection of qualifying episodes. A coverage audit
of the same $328{,}291$ samples found complete MAP coverage within
$90\%$ of B prediction windows and $75\%$ of C prediction windows;
gaps lasting at least $60$\,s occurred within the prediction horizons
of $2{,}677$ B-negative samples ($0.9\%$) and $13{,}372$ C-negative
samples ($4.8\%$). These percentages describe long-gap occurrence, not
bounds on missed-event frequency: shorter gaps can also interrupt
otherwise qualifying low-MAP runs, and an onset near the end of a window
is confirmed with data beyond it. No labels were changed.

Features are $60$\,s summaries of arterial pressures, heart rate and
oxygen saturation with demographics (F-full), or heart rate, saturation
and demographics only (F-noabp). Folds are grouped by case.

\textbf{PhysioNet/CinC 2019} \citep{reyna2020physionet}: training set B,
$20{,}000$ patients from a hospital system outside MIMIC, the released
challenge label (positive from six hours before Sepsis-3 onset onward,
including post-onset samples) at every fourth hour ($197{,}876$ samples, prevalence
$1.4\%$), $24$\,h lookback summaries of the $34$ released variables
(F-full) or without the six SOFA-component variables (F-noSOFA). The
Sepsis-3 rule \citep{singer2016sepsis3} also reads suspicion-of-infection
timing, which is not released. Folds are grouped by patient.

\paragraph{Cut-off for the reconstruction score.}
An unweighted gradient-boosted model scored at its default $0.5$
cut-off is uninformative on the rare MIMIC-IV-ED outcomes, because that
cut predicts almost no positives although the continuous score is
informative: on in-hospital death ($0.9\%$ prevalence) it gives
balanced accuracy $0.50$ against AUROC $0.907$,
while the class-weighted model at the same cut-off gives $0.83$. The
first run of \tableref{tab:public} and \tableref{tab:strength} used the
unweighted model; the recomputation raised the early-prediction and
rare-outcome values by up to $0.27$ (hypotension at five minutes,
$0.523$ to $0.793$); the identities, alarms and logistic AUROCs come
from other models and were not recomputed, and only the gradient-boosted
reconstruction scores changed. A Youden cut-off chosen on the test split gives
$0.84$ on in-hospital death but is optimistic, since it reads the test
labels.
\begin{table}[htbp]
\floatconts
  {tab:five}%
  {\caption{Five public benchmarks under the same diagnostics. The
   regime names the relation between the label rule's input and the
   feature window.}}%
  {\footnotesize\setlength{\tabcolsep}{5pt}{%
   \begin{tabular}{@{}>{\raggedright\arraybackslash}p{2.3cm}>{\raggedright\arraybackslash}p{4.2cm}>{\raggedright\arraybackslash}p{6.4cm}>{\raggedright\arraybackslash}p{2.2cm}@{}}
   \toprule
   \textbf{Benchmark} & \textbf{Label rule} & \textbf{Finding} & \textbf{Regime} \\
   \midrule
   NHANES diabetes & HbA1c $\geq 6.5\%$; composite rule & identity with HbA1c among features; composite partial ($.943$) & Tier~1: HbA1c rule; Tier~2: composite \\
   VitalDB hypotension & MAP $<65$ now; episode in $5$ or $15$\,min & now: identity on MAP; ahead: AUROC $.83$/$.77$, no alarm & Tier~1 now; Tier~3 ahead \\
   MIMIC-IV AKI & KDIGO creatinine rise over $48$\,h / $7$\,d & partial ($.948$) with within-stay trajectory features; identity when window covers the $7$-day lookback & trajectory rule; Tier~2 \\
   PhysioNet 2019 sepsis & SepsisLabel, from $6$\,h before Sepsis-3 onset onward & AUROC $.774$, unchanged without SOFA variables & Tier~3 \\
   MIMIC-IV-ED & hospitalization; death or ICU $\leq 12$\,h; return $\leq 72$\,h & label-defining fields absent from features; no targeted construction identified; recovery AUROC $\leq .907$ & no targeted construction identified \\
   \bottomrule
   \end{tabular}}}
\end{table}

\ifshortbody
\begin{table}[!t]
\floatconts
  {tab:planted}%
  {\caption{Leaks planted into the MIMIC-IV-ED feature matrix.
   \emph{Fired}: which of the four diagnostic alarms fired. Three are
   strict: rule agreement exactly $1$, seed spread exactly $0$, disjoint
   single-feature class ranges. The fourth, a near-pure value mapping,
   is checked in sample on columns with at most $12$ distinct values:
   each value holding at least $1\%$ of rows maps to one class in at
   least $99\%$ of its rows. Baselines: hospitalization
   AUROC $.810$, critical $.870$.}}%
  {\footnotesize\setlength{\tabcolsep}{4pt}{%
   \begin{tabular}{@{}>{\raggedright\arraybackslash}p{4.2cm}>{\raggedright\arraybackslash}p{3.0cm}rr>{\raggedright\arraybackslash}p{3.9cm}>{\raggedright\arraybackslash}p{1.9cm}@{}}
   \toprule
   \textbf{Planted} & \textbf{Mechanism} & \textbf{AUROC} & \textbf{rule} & \textbf{Fired} & \textbf{Caught} \\
   \midrule
   hours to ICU, absence as sentinel; ICU-transfer target & shared measurement (L1/L2) & $.997$ & $1.000$ & rule agreement, range on that column & yes \\
   same column; composite critical target & shared measurement, disjunction & $.993$ & $.997$ & none & score only \\
   same column, absence imputed to median; critical target & shared measurement; median-imputed absence & $.871$ & $.068$ & none & no alarm \\
   temperature in $^\circ$C for positives, $^\circ$F for negatives; hospitalization target & processing route (L3) & $1.000$ & -- & zero spread, range & yes \\
   acuity $+0.5$ for positives; hospitalization target & categorical write-back (L4/L5) & $1.000$ & -- & zero spread, near-pure values & yes \\
   disposition $=$ admitted (real column); hospitalization target & near-synonym & $.944$ & $.893$ & none & score only \\
   comorbidities incl.\ current admission; hospitalization target & temporal leak & $.851$ & -- & none & \textbf{no} \\
   \bottomrule
   \end{tabular}}}
\end{table}
\fi

\begin{table}[htbp]
\floatconts
  {tab:strength}%
  {\caption{A feature equal to the hospitalization label with
   probability $p$ and to its complement otherwise, drawn once per $p$
   and fixed across the $20$ fold seeds. Alarms are the four of
   \tableref{tab:planted}; \emph{label prediction} is the
   class-weighted gradient-boosted balanced accuracy predicting the
   hospitalization label from the full feature set including the planted
   column (\tableref{tab:reconstruction-terms}).}}%
  {\scriptsize\setlength{\tabcolsep}{5pt}{%
   \begin{tabular}{lrrrrrr}
   \toprule
   $p$ & $.60$ & $.80$ & $.90$ & $.95$ & $.99$ & $1.00$ \\
   \midrule
   rule agreement & $.601$ & $.799$ & $.900$ & $.951$ & $.989$ & $1.000$ \\
   AUROC           & $.822$ & $.902$ & $.955$ & $.980$ & $.996$ & $1.000$ \\
   label prediction (BA) & $.750$ & $.831$ & $.907$ & $.953$ & $.989$ & $1.000$ \\
   alarms fired    & $0$ & $0$ & $0$ & $0$ & $0$ & $4$ \\
   \bottomrule
   \end{tabular}}}
\end{table}

\FloatBarrier
\section{Cohort provenance and the pre-specified protocol}
\label{app:protocol}

\paragraph{Cohort assembly and matching.}
A study is edema-positive if the CheXpert \texttt{Edema} label is $1$
for any view within it (the study-level label is the maximum over
views). Each subject contributes one \emph{index} study, their earliest
edema-positive one, ties broken by \texttt{study\_id}; the $935$
studies are therefore $935$ distinct subjects. Each index study is
matched to the NT-proBNP measurement nearest in absolute time within
$\pm168$\,h, using the MIMIC-IV \texttt{charttime} and
\texttt{valuenum} fields. Matching is symmetric, a measurement after
the radiograph being eligible on the same terms as one before it, and
$274$ of the $317$ matches are in fact pre-imaging; no two candidate measurements were equidistant for any of the $317$
matched studies, so no tie rule was exercised, and the search is not restricted to a single
admission. Values come from one \texttt{itemid} with uniform pg/mL
units, so no unit harmonization or outlier trimming is applied. The
largest retained offset is $165.9$\,h.

The expansion in \sectionref{sec:collapse} rests on applying an existing
selection rule to further partitions. A reader's first question about any
expanded cohort is whether the new cases are drawn from the same
population as the old, so we record how that was established, including a
correction the check produced.

\paragraph{Pre-specification.}
Every decision governing the expansion (cohort rule, uncertainty
handling, NT-proBNP window and threshold, annotation prompt, sampling
parameters, seed, rubric, parse-rate threshold, sampling of the accept
arm, and the reading to be given to each possible outcome of the
association test) was written to a protocol file and committed before
any expanded case was inspected and before any expanded label existed.
Two amendments were made, both recorded in that file with dates and
reasons, and both before the first expanded annotation. The protocol and
its amendments are in the supplementary material.

\paragraph{Calibration.}
The protocol required the selection rule to be re-applied to the original
partition before extending it, with three bands fixed in advance
determining how the expansion would be written up according to how many
of the original rule-unsafe cases it recovered. Re-deriving the rule on that
partition returned all $23$ rule-unsafe cases and reproduced the original
$935$-study cohort exactly, subject for subject.

\paragraph{What the calibration corrected.}
Code tracing corrected the initial protocol's description of image-model-based
selection: the original cohort used study-level CheXpert
\texttt{Edema == 1} and the earliest positive study per subject, while
$p_{\text{edema}}$ was a feature only.
The caveat describing report-label selection as a different criterion was
therefore withdrawn, and the expansion applied the verified original rule
to nine further partitions.

\section{What the annotation cohort cannot measure}
\label{app:limits}

Images were not retrieved or reprocessed for the expanded partitions,
which is why the expansion is affordable. It also bounds what can be computed there.
$p_{\text{edema}}$, the NT-proBNP-gradient feature defined as
$(1-\text{bnp\_norm}) \times p_{\text{edema}}$, and the composite
reliability scores that contain $p_{\text{edema}}$ are all unavailable
without images. Agreement against the three-way $G(x)$ is unavailable for
the separate reason given in \sectionref{sec:collapse}. What the expansion
does deliver is inter-annotator agreement at scale, the endpoint
distribution, and the association test.

One observation survives the restriction.
$p_{\text{edema}}$ spans $0.9995$--$0.9998$ across the $317$
NT-proBNP-matched studies and $0.9996$--$0.9998$ across the $23$ rule-unsafe studies. On
precisely the cases the benchmark exists to study, the
disease-confidence input is very nearly a constant, so the
NT-proBNP-gradient feature is there approximately a monotone function of
NT-proBNP alone. The $p_{\text{edema}}$ figures quoted in this paragraph
come from the cohort pipeline, which reads the early-stopped training
run of the image model and takes, per study, the DICOM of maximum
$p_{\text{edema}}$. The governance table from which the creatinine
replication (\sectionref{sec:recipe}) and the fine threshold sweep
(\appendixref{app:config}) take their $p_{\text{edema}}$ input was
built from an earlier ten-epoch training run of the same architecture
on the same $1{,}299$ radiographs, aggregated the same way; its values
are lower ($0.9964$--$0.9989$). The per-study maxima of the two runs
differ by $0.0009$ to $0.0031$, and the two runs pick the same DICOM
for $87.7\%$ of the $317$ studies. Nothing in the argument turns on
the run, but the source is stated wherever a value is quoted so that
the intervals are not read as inconsistent.

\end{document}